\documentclass[journal]{IEEEtran}
\usepackage{amsmath,amsfonts,amssymb}
\usepackage{array}
\usepackage[caption=false,font=footnotesize,labelfont=sf,textfont=sf]{subfig}
\usepackage{textcomp}
\usepackage{stfloats}
\usepackage{url}
\usepackage{graphicx}
\usepackage{cite}
\usepackage{booktabs}
\usepackage{tabularx}
\usepackage[hidelinks]{hyperref}
\graphicspath{{figs/}}
\newcolumntype{L}{>{\raggedright\arraybackslash}X}
\newcolumntype{P}[1]{>{\raggedright\arraybackslash}p{#1}}
\newcolumntype{C}[1]{>{\centering\arraybackslash}p{#1}}
\newcommand{\code}[1]{\texttt{#1}}
\newcommand{\degree}{$^{\circ}$}

\begin{document}

\title{Agentic Robotic Ultrasound with an LLM Coding Agent}

\author{Joonho~Seo*, Seongbo~Shim, and~Deokgi~Jeong%
\thanks{Preprint. December 2026.}%
\thanks{The authors are with the Department of Robot Applications, Korea Institute of Machinery and Materials, Daegu, Korea.}%
\thanks{Corresponding author: Joonho Seo (e-mail: jhseo@kimm.re.kr).}%
\thanks{Supplementary videos of the experiments are available online.\protect\\
Scenario~1: \protect\url{https://youtu.be/r75HuETwBKY}\protect\\
Scenario~2: \protect\url{https://youtu.be/emrsdh1-o-E}\protect\\
Scenario~3: \protect\url{https://youtu.be/2zzUXarfWIE}}}

\markboth{}%
{Seo \MakeLowercase{\textit{et al.}}: Agentic Robotic Ultrasound}

\maketitle

\begin{abstract}
Autonomous robotic ultrasound has relied on organ-specific imitation-learning policies or predesigned scan procedures, so data collection and training, or procedure design, must be repeated whenever the target organ or examination purpose changes. This paper proposes agentic robotic ultrasound, in which a large language model (LLM) coding agent writes the control code itself, instead of calling prepared tools, and scans autonomously from natural-language instructions. A general-purpose coding agent without task-specific training or fine-tuning was given only shell access, together with a device description, safety rules, and task instructions in natural language. The agent mapped the anatomical terms in the instructions to positions and directions on the scan target, wrote perception, calibration, and force-control code to bring the probe into contact, and interpreted the ultrasound images to decide the next probe motion. Three tasks were evaluated on an upper-abdominal phantom: a caudal scan from the epigastrium, acquisition of the short- and long-axis views of the kidney, and the search for and revisit of a liver lesion. In 15 runs with the phantom repositioned before each run, the agent completed the tasks without user guidance and met the success criteria in 12 (80\%). Because the agent states the reason for each scanning motion in natural language, a human can review and correct it verbally, and the resulting procedures and code are accumulated, after human approval, in a skill plugin for reuse in later tasks. This study shows that LLM-based robot control can extend beyond object manipulation to medical robotic tasks requiring both anatomical knowledge and contact control.
\end{abstract}


\section{Introduction}
\label{sec:intro}

\IEEEPARstart{U}{ltrasound} examination involves no radiation exposure and provides real-time images, but the image quality depends strongly on the skill of the operator. Robotic ultrasound attempts to reduce this dependence by controlling the position and contact force of the probe precisely, and the focus of research has been shifting from teleoperation to autonomous scanning. Jiang \emph{et al.} identified contact-force control, optimization of the probe orientation, and navigation to standard planes as the challenges of autonomous scanning \cite{jiang2023survey}. Early studies on autonomous scanning registered a scan trajectory, planned on images acquired in advance, to the patient with a depth camera and followed that trajectory while maintaining contact through force control of the robot \cite{virga2016,hennersperger2017}. Constant-force contact control \cite{gilbertson2015} and alignment of the probe with the surface normal using the confidence map of the ultrasound image and force measurements \cite{jiang2020normal} have also been studied. Most research on autonomous scanning follows one of two approaches. One trains a policy that moves the probe to a standard plane. Li \emph{et al.} controlled the six-degree-of-freedom pose of the probe by deep reinforcement learning in a simulation built from spinal ultrasound data and reached standard planes \cite{li2021drl}; Bi \emph{et al.} trained an imitation-learning policy from freehand scanning demonstrations and reported success rates of 88--96\% in acquiring standard planes of the kidney, gallbladder, and liver in 16 participants \cite{bi2026anatomy}; and Li \emph{et al.} acquired standard planes of the liver with a lightweight robot mounted on the abdomen \cite{li2025liver}. The other uses organ templates or predefined scan trajectories; Ma and Zhang registered partial observations from an exploratory scan to a kidney template and then performed a pivoting scan aligned with the long axis of the kidney \cite{ma2026kidney}. Both approaches report high performance but require organ-specific data or templates, so data collection and policy training must be repeated for every new organ or examination purpose.

The existing approaches have one further problem that more data alone cannot solve. The probe motions of an operator derive from anatomical knowledge and image interpretation. The expert demonstrations collected to fine-tune an imitation-learning policy record only the images and the motions, and not why those motions were chosen. An imitation-learning policy therefore has to learn the reasons behind the probe motions indirectly from the expert demonstrations, and there is no guarantee that those reasons carry over to organs, poses, or examination purposes that the demonstrations do not cover. A recent study on an ultrasound vision-language-action (VLA) model has likewise pointed out that demonstration-based methods mainly learn low-level motion patterns without explicitly modeling high-level clinical objectives, which limits their adaptation to new examination protocols and targets \cite{zhang2026usvla}.

Approaches based on large language models (LLMs) offer a different approach to this problem. An LLM already has knowledge of anatomy, radiology, and robotics, can use that knowledge in explicit reasoning, and can control a robot by writing code. SayCan constrained the actions proposed by an LLM with the value functions of pretrained skills \cite{ahn2022saycan}, and Code as Policies had an LLM write policy code that composes perception outputs with the application programming interfaces (APIs) of control primitives \cite{liang2022cap}. Subsequent work has reported a coding agent that rewrites the entire controller code on the basis of trial outcomes \cite{kumar2026aor}, a benchmark for evaluating the robot manipulation performance of coding agents \cite{fu2026capx}, and the application of an unmodified agent framework to manipulation tasks \cite{tsui2026faea}.

Research in this direction increased rapidly in the second half of 2026. OpenRUA gave an off-the-shelf coding agent only terminal access to ROS~2 and had it write control programs without predefined primitives, with evaluation on simulation benchmarks \cite{chu2026openrua}; Talwar \emph{et al.} carried out manipulation tasks on a real UR3e with a coding agent based on a locally served model while placing the kinematics and safety limits outside the agent \cite{talwar2026local}. The design of the tool interface (harness) used by the agent \cite{gao2026hexashell,ge2026urai}, a harness for safety \cite{xu2026safeharness}, and a scheme in which the agent writes policy-training code and iteratively improves it on a real robot \cite{xiao2026enpire} have also been reported. This line of work is referred to as ``agentic robotics'' \cite{grid2026agentic}, ``robot-use agents'' \cite{chu2026openrua}, or ``robot coding agents'' \cite{gao2026hexashell}, and the terminology has not yet been standardized. Following \cite{grid2026agentic}, this paper uses the term agentic robotics for robot systems in which, instead of training task-specific policies, a foundation-model agent orchestrates tools, verifies outcomes, and adapts. This definition also covers the case in which the agent calls learned policies as tools; among these cases, this paper addresses the one in which the agent writes the control code itself.

Coding agents have also begun to be applied to medical robots. AGRO-SUVIDE evaluated, in 340 trials on a surgical robot (dVRK), a scheme in which the agent identifies the skills of a task from a single expert demonstration and writes skill code on top of a prepared library \cite{jin2026agro}. EndoRSI had a coding agent repeatedly revise a policy on the basis of failure records from a real endoscopic robot; the rule-based controller written by the agent failed in all 16 attempts, and it was the policy trained by the agent that raised the success rate \cite{ng2026endorsi}. In both studies the agent relied on demonstration data and a prepared library, or on a learned policy.

LLMs have also begun to be used in robotic ultrasound, but in the studies to date the role of the LLM has been limited to selecting among tools implemented in advance by the researchers. Xu \emph{et al.} provided an LLM with a knowledge database of ultrasound operation and with API knowledge and converted verbal commands into motion plans \cite{xu2024miccai,xu2024arxiv}. USPilot combines an LLM fine-tuned for ultrasound tasks with a graph-neural-network planner to manage the APIs of an ultrasound robot \cite{chen2025uspilot}. The agent of Bi \emph{et al.} reads scanning guidelines and calls the software tools provided; with an LLM fine-tuned by reinforcement learning, it scanned the gallbladder, spine, and kidney with a real robot \cite{bi2026agent}. Bi \emph{et al.} also described their system as agentic, but there the LLM agent (Qwen3-4B) does not write code; it selects and calls tools implemented by the researchers (trajectory planning, robot execution, contact adjustment, and so on). RAG-RUSS uses retrieval-augmented generation to explain the current stage of a carotid examination and to plan the next probe motion, and was evaluated on ultrasound volumes acquired from volunteers \cite{huang2026ragruss}. EmbodiedUS-FS divides the system into a slow layer responsible for task planning and a fast layer responsible for image- and force-based closed-loop control, and evaluated planning and the task success rate on a synthetic dataset \cite{zhang2026fs}. Song \emph{et al.} had an LLM without fine-tuning convert the spoken commands of a physician into robot-control API calls \cite{song2025ivs}. Apart from agent-based approaches, the training of VLA models for ultrasound scanning has been reported \cite{zhang2026usvla,wu2026forceu}. In these studies, contact, force control, scan trajectories, and image recognition are either implemented by the researchers as ultrasound-specific APIs or learned from demonstration data. The work that the system can perform is therefore confined to the scope of the prepared APIs or the training data, and researchers have to rebuild the tools or the data for a new organ or examination purpose. The task-specific design cost mentioned above thus remains.

In contrast, in this study the agent writes even the perception, calibration, and force-control code itself. An agent has written force-control code in FORCA, in which a coding agent, taking images and wrist force/torque measurements as input, wrote programs for contact probing and force-responsive motion and performed five object-manipulation tasks, including drawer opening, wiping, and peeling, on a real UR5e \cite{tan2026forca}. Ultrasound scanning places different demands on agentic robotics than such object manipulation does. The probe stays in contact with a soft skin surface while maintaining a constant force, or scans along the surface. Moreover, success is determined not by the position of an object but by the content of an image, and the target is given in anatomical terms.

This study addresses agentic robotic ultrasound, the application of agentic robotics to ultrasound scanning, and poses the following question: how far can a general-purpose coding agent go without ultrasound-specific APIs or a library of scanning skills? The agent is given only shell access to the host computer of the robotic ultrasound equipment, together with a device description, safety rules, and task goals in natural language. Everything else it has to do by itself: checking the device connections, identifying the coordinate frames, performing the calibration, writing the force controller, devising the scanning strategy, and interpreting the images.

The contributions of this paper, which distinguish it from the studies above, are as follows.
\begin{enumerate}
\item To the best of the authors' knowledge, this study is the first to show robotic ultrasound that operates without demonstration data or ultrasound-specific APIs. A general-purpose coding agent with no task-specific training or fine-tuning wrote and executed all the required code by itself and performed contact, scanning, organ search, standard-view acquisition, and lesion revisit. Applying the robot to a new organ or examination purpose required only a natural-language instruction.
\item Three scanning scenarios were designed on an abdominal phantom and agentic robotic ultrasound was applied to them, and an analysis is given of the code that the agent wrote for each task, how it processed and interpreted the data, and the reasons for which it then chose each probe motion. The reproducibility of agentic robotic ultrasound was evaluated in repeated runs with the phantom repositioned for each run.
\item A method is presented for accumulating the experience of the agent in documents and code rather than in model weights. After human approval, the know-how and code obtained in the experiments are recorded in a versioned skill plugin (rules, know-how documents, and scripts), which serves as the starting point of the next task.
\end{enumerate}

The remainder of this paper is organized as follows. Section~\ref{sec:method} describes the method of agentic robotic ultrasound, from the system architecture and the work loop of the agent to the skill plugin. Section~\ref{sec:exp} presents the experimental system and the results of the three scenarios. Section~\ref{sec:discussion} discusses the implications and limitations of the results, and Section~\ref{sec:conclusion} concludes the paper.

\section{Materials and Methods}
\label{sec:method}

\subsection{Agentic Robotic Ultrasound System}
\label{sec:system}

In ultrasound scanning, the target is given in anatomical terms, lies inside the body, and cannot be seen from the body surface, and success is judged by whether the target structure appears in the ultrasound image in the correct view. The agent therefore has to convert a target given in natural language into a position on the body surface, interpret what the acquired image shows based on anatomical knowledge, and decide the next probe motion from that interpretation. In addition, the probe must be able to stay in contact with a soft surface while maintaining a prescribed force, or to scan along a given path while in contact, and this control has to run far faster than the decision cycle of the agent.
\begin{figure*}[!t]
\centering
\includegraphics[width=0.74\textwidth]{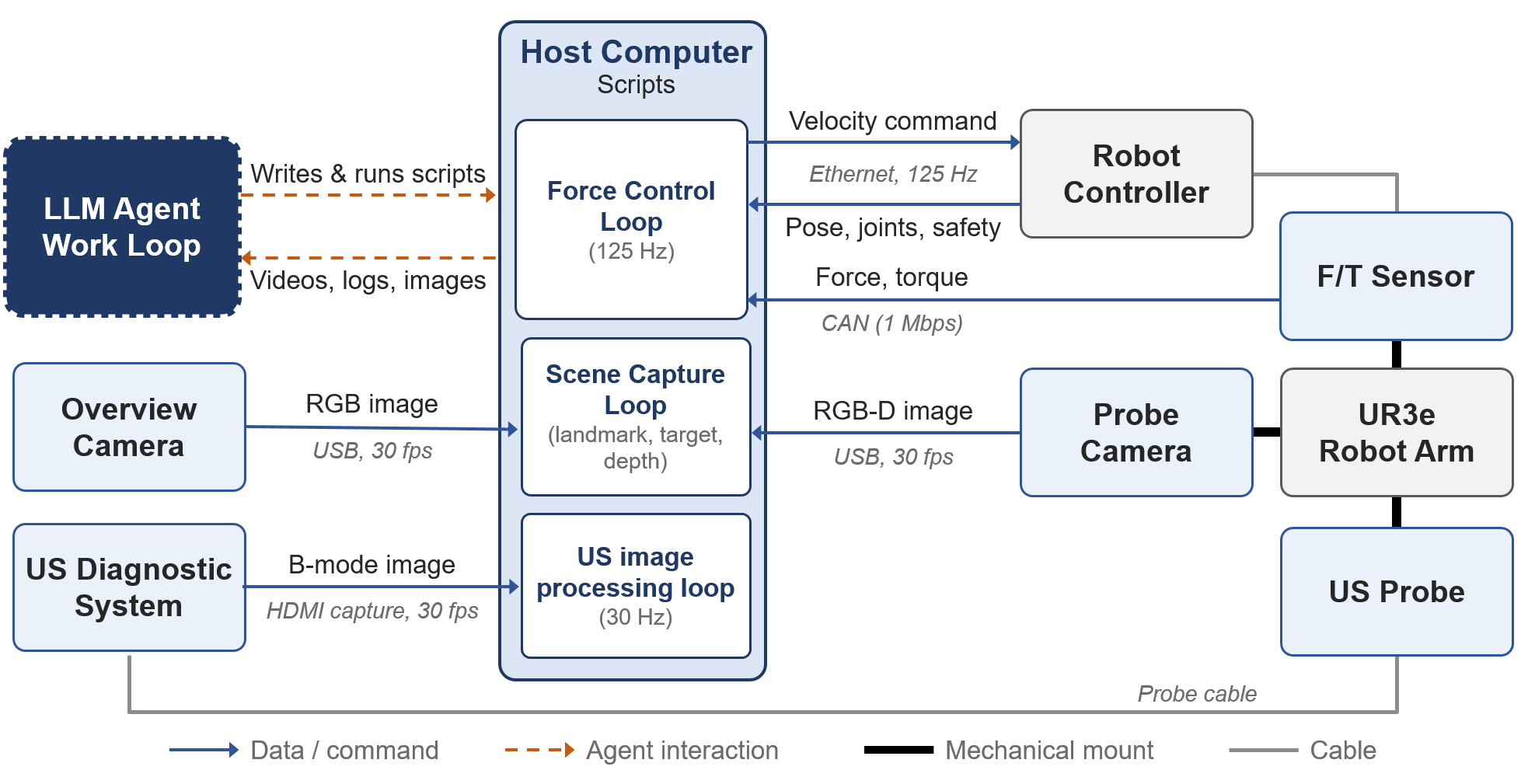}
\caption{Device connections and data flow. The control path from the force/torque measurements to the velocity commands runs within the script without passing through the agent, and the agent reads the recording and the log after a run has ended.}
\label{fig:dataflow}
\end{figure*}

These requirements determine the design of the method. First, locating the target and interpreting the images are assigned to the agent, which has knowledge of anatomy and ultrasound imaging. Second, force control during contact is handled in real time by code written by the agent, and the agent reads the logs, interprets the images, and decides the next motion after a run has ended or while the probe is held in contact. Third, the safety limits and operating rules are set by the user, and the code and know-how obtained in one task are accumulated so that they can be used in the next.

A system that matches this design consists of a robot arm that moves the probe, a force/torque sensor that measures the contact force, an ultrasound scanner, two cameras, and a single host computer to which all of these devices are connected. The probe camera is an RGB-D camera that moves with the probe; it provides the three-dimensional coordinates and the normal of the surface, from which the contact height and the probe orientation are determined. The overview camera observes the whole scan target and the robot, and the agent determines the pose and orientation of the target from its image. There is no control connection between the ultrasound scanner and the host computer; the host computer only receives the screen of the scanner as video. The communication with the agent and the execution of the scripts written by the agent take place on this host computer.

The agent is a general-purpose coding agent and undergoes no training or fine-tuning for the tasks. Its three tools, namely executing shell commands, reading and writing files, and viewing image files, are not specific to robots or ultrasound. The agent does not send commands to the robot directly; it writes Python scripts and runs them in the shell, and the scripts communicate with the devices. Since a single agent decision takes from several seconds to tens of seconds, real-time control during contact is handled by a 125\,Hz control loop within the scripts. In terms of the three-layer architecture of agentic robotics \cite{grid2026agentic}, the agent corresponds to the reasoning, orchestration, and verification layer (S2), the scripts to the layer of callable modules (S1), and the force-control loop and the robot controller to the real-time control layer (S0); in the present system, the code of S1 and S0 is also written by the agent.

Fig.~\ref{fig:dataflow} shows the components of the system, their connections, and data flow. On the host computer, three script loops written by the agent in the LLM Agent Work Loop run. The force control loop takes the measurements of the force/torque sensor and the pose of the robot as input and sends velocity commands to the robot; the scene capture loop processes the images of the probe camera and the overview camera; and the ultrasound image processing loop processes and records the B-mode images received from the ultrasound scanner. The force control loop runs within the script without waiting for the agent's decision. The agent reads the results recorded by these loops and decides the next action. The camera images are used before the robot moves, for assessing the scene and for computing the 3-D coordinates of the target point, and the ultrasound images are interpreted after a script has finished or while the probe is held in contact.

\subsection{LLM Agent Work Loop}
\label{sec:loop}

\begin{figure*}[!t]
\centering
\includegraphics[width=0.78\textwidth]{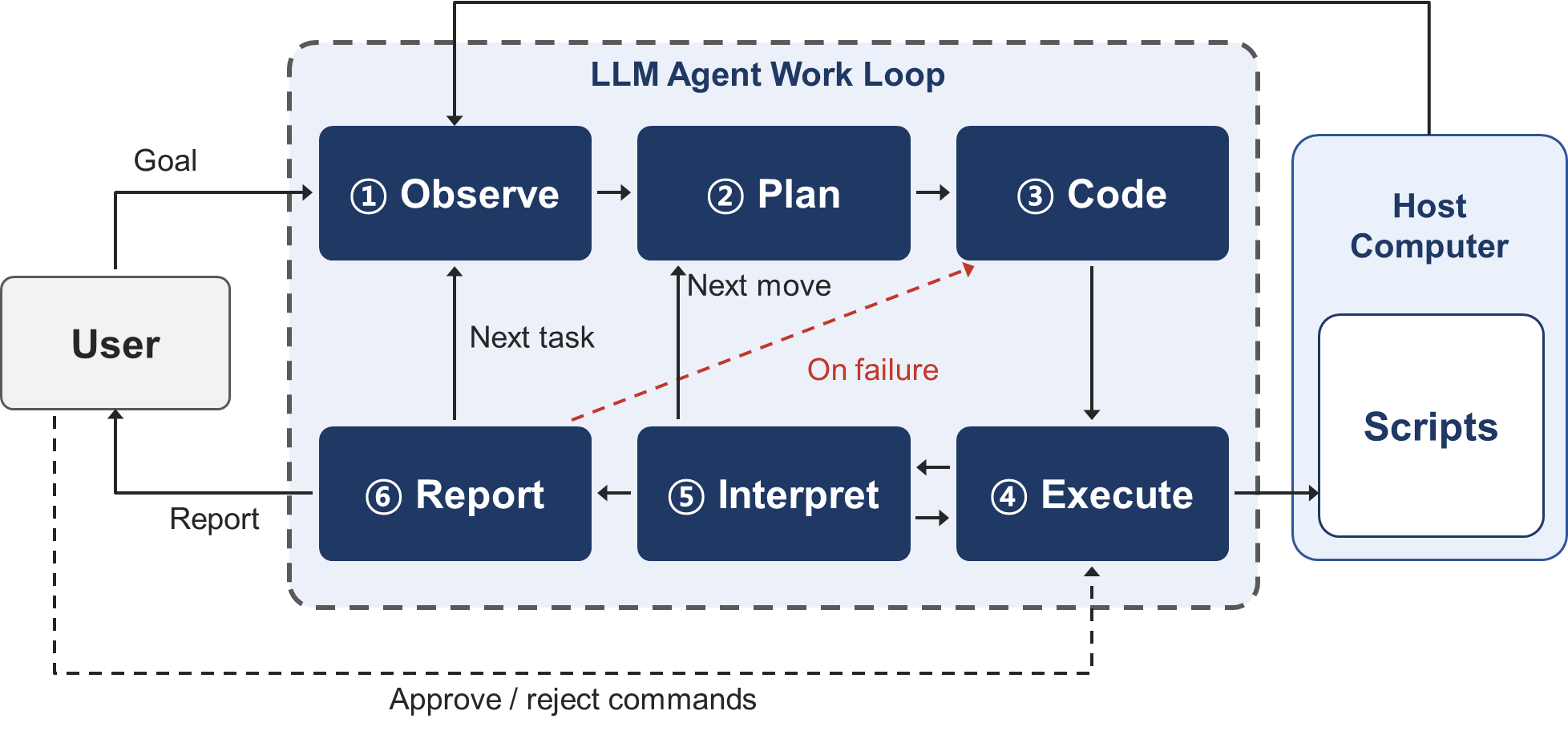}
\caption{Work loop of the LLM agent. The agent receives information from the user and the host computer and carries out a task in six steps.}
\label{fig:loop}
\end{figure*}

The agent repeats a work loop of six steps, as shown in Fig.~\ref{fig:loop}. First, it acquires and inspects the images of the two cameras and the B-mode ultrasound image, and reads the states of the robot and the sensor (Observe). Next, it determines the pose and anatomical orientation of the phantom in the scene and estimates where the target lies and plans the scan path (Plan), and then prepares the script that carries out the plan: if a script already written can carry it out, the agent only sets its arguments; otherwise it writes or modifies a script (Code). It then confirms in the camera image that no person is in the workspace and runs the script, which drives the robot and records the ultrasound images, forces, and positions (Execute). When the run has ended, it identifies which structures appear in the recorded ultrasound images and checks whether the force stayed within the limit specified by the user (Interpret). If the task is not finished, it determines from this interpretation the position and angle at which the probe should be placed next and returns to the Plan step. Interpretation can also take place during execution. While the script holds the probe still at the target contact force, the agent passes the displacement or the rotation angle that it has determined from the images to the script, which then continues the motion with that value. Finally, the agent reports to the user the result, its rationale, and the options for subsequent work; in the case of a failure, it identifies the cause and returns to the Code step. The user stands outside this loop, presenting the goal and receiving the report, and can approve or reject each command that the agent is about to execute.

In the Plan and Interpret steps of this loop, the agent uses knowledge of anatomy and ultrasound imaging. This knowledge was not provided by the user; the agent already knew it. The knowledge used by the agent in this study can be classified into eight kinds, as listed in Table~\ref{tab:knowledge}.

\begin{table*}[!t]
\caption{Use of the Agent's Knowledge of Anatomy and Diagnostic Ultrasound in the Tasks}
\label{tab:knowledge}
\centering
\footnotesize
\begin{tabularx}{\textwidth}{P{0.19\textwidth} P{0.21\textwidth} L}
\toprule
Knowledge & Role in the task & Use of knowledge in the scenarios \\
\midrule
Relation between anatomical terms and surface landmarks & Converts a target given in natural language into a position on the body surface & The epigastrium lies below the apex at which the left and right costal arches meet (Scenario~1). The kidney lies 4--8\,cm lateral to the spine, between the level below the 11th--12th ribs and the L3 level (Scenario~2). The liver lies below the right ribs and below the epigastrium (Scenario~3) \\
\addlinespace
Orientation of the body & Determines the pose of the target, the craniocaudal direction, and left and right & The supine and prone positions were distinguished (Scenarios~1--3). The cranial direction was determined from the fact that the ribs slope caudally as they run laterally from the spine (Scenario~2) \\
\addlinespace
Shape and orientation of organs & Determines the probe orientation and the scan plan & Because the kidney is elongated craniocaudally, the search line was set parallel to the spine (Scenario~2). To find candidate lesions whose positions were unknown, a wide area was scanned with three search lines (Scenario~3) \\
\addlinespace
Relation between surface curvature and contact & Determines where to place the probe & The point at which the slope below the xiphoid process ends was found from the surface height and normal and taken as the contact point (Scenario~1). Because a lateral force is added on the slope of a costal arch, the search lines were kept 2\,cm away from the slope (Scenario~3) \\
\addlinespace
Appearance of organs and standard views in ultrasound images & Identifies which view is observed and whether the target is visible & The short-axis view of the kidney (a ring of parenchyma and the renal sinus), the long-axis view (parenchyma continuing to both ends), and the acoustic shadows of the ribs (Scenario~2). Round hyperechoic nodules were distinguished from cross sections of vessels and the gallbladder (Scenario~3) \\
\addlinespace
Relation between probe pose and image plane & Determines the next probe motion & When the cross section of the kidney grew and then shrank while the probe moved, the image plane was inferred to cut across the long axis of the kidney, and the long-axis view was searched for by rotating the probe at the short-axis view through the center of the kidney (Scenario~2). Because even a small difference in tilt takes a lesion seen in the search out of the image when it is revisited, the revisit used the same pose as the search (Scenario~3) \\
\addlinespace
Causes of a missing image & Determines the response when the image is lost & Lack of gel, tilt of the surface, and a frozen scanner screen were distinguished by different observations (Scenarios~1 and~3) \\
\addlinespace
Conventions for measuring and reporting anatomical structures & Determines the values to report & Lesions were reported by diameter and depth (Scenario~3) \\
\bottomrule
\end{tabularx}
\vspace{-2pt}
\end{table*}

\subsection{User Input}
\label{sec:input}

The user provides the agent with three inputs. The first is a description of the devices: a few sentences stating which devices are mounted and how, together with a photograph of the whole system. The second is the operating rules, which concern safety, such as the upper limit of the contact force, the action to take when there is a problem with a device connection, and checking the workspace before moving the robot. The third is the task instruction, which consists of one or two sentences of natural language and states only the goal and not the method. The rules are written in a project instruction file, which the agent reads every time it starts work. In addition, the location of existing code that contains the device addresses and communication interfaces is provided for reference. The inputs other than the task instructions were provided once, before the first scenario, and are listed in Table~\ref{tab:input}.

\begin{table}[!t]
\caption{Initial User Inputs to the Agent}
\label{tab:input}
\centering
\footnotesize
\begin{tabularx}{\columnwidth}{P{0.19\columnwidth} L}
\toprule
Input & Content \\
\midrule
Device description & A photograph of the whole system. A force/torque sensor and a probe are mounted at the end of the robot. There are two cameras (one for checking the contact of the probe and one for the overall view). The target is an ultrasound training phantom. The B-mode ultrasound image of the scanner can be received through a capture board \\
\addlinespace
Reference code & Location of the existing code with which the same equipment was teleoperated: the robot address, the force-sensor interface, and the image region of the ultrasound screen \\
\addlinespace
Visualization & Open windows that display the ultrasound image and the contact force \\
\addlinespace
Rules & (i) Keep the resultant force at or below 3\,N; a force above 5\,N is regarded as a collision and a failed experiment, and the robot returns to the home position. 

(ii) If there is a problem with the connection of the robot, a camera, or the sensor, do not try to fix it; stop and report. 

(iii) Before moving the robot, check with the overview camera that no hand is in the workspace. 

(iv) If the ultrasound image does not appear properly, request reapplication of gel. 

(v) Regard a pressing force of 0.35\,N as contact; if the ultrasound image is still poor, press along the normal direction, but never beyond 3\,N \\
\bottomrule
\end{tabularx}
\end{table}

\subsection{Agent-Generated Scripts}
\label{sec:scripts}

During the experiments, the agent wrote all the scripts needed for the tasks itself. The user did not specify the structure or the algorithms of the scripts, and the agent took only the robot address, the force-sensor interface, and the region of the B-mode image in the captured video from the reference code. The scripts fall into the following five groups by function.

\subsubsection{Calibration and Surface Measurement}
The agent wrote a script that computes the transformation between the camera images and the robot coordinate frame. The script first discovers the cameras and the ultrasound capture device connected to the host computer. Since the position and orientation of the probe camera relative to the robot flange are not given, they are obtained by computing the motion of the camera from depth images taken while the robot is rotated in small steps about the center of the flange. With this transformation, points in the depth image are transformed into robot coordinates, and a plane is fitted to the points around the target point to compute the height and the normal of the surface.

\subsubsection{Force Control and Safety}
Maintaining a constant contact force is a problem that has been addressed in earlier work on ultrasound scanning \cite{gilbertson2015}. For this purpose, the agent wrote a script that performs admittance control. The script takes the sign-inverted, low-pass-filtered $z$-axis force of the sensor as the pressing force $F_p$ along the probe axis. The filter is of first order with a coefficient of 0.3 (a cutoff frequency of about 7\,Hz at 125\,Hz). Only the force along the probe axis is used to control the pressing force, whereas the resultant of the three-axis forces and the torque are used for the safety decisions described below. The probe orientation is determined not from the force but from the surface normal obtained from the depth image. The velocity $v_n$ in the contact direction is set in proportion to the difference between the target pressing force $F_d$ and the pressing force $F_p$ as
\begin{equation}
v_n = \mathrm{sat}\bigl(K_p\,(F_d - F_p),\ \pm v_{\max}\bigr)
\label{eq:vn}
\end{equation}
where $K_p = 0.004$\,(m/s)/N is the control gain and $\mathrm{sat}$ limits the velocity to within the bound $v_{\max} = 10$\,mm/s. This corresponds to admittance control with a virtual damping of $1/K_p = 250$\,N$\cdot$s/m. The velocity $v_t$ along the surface is applied only while contact is established and is given by
\begin{equation}
v_t = v_s \cdot \mathbf{1}\bigl[F_p \ge F_{\min}\ \wedge\ \lVert F \rVert \le 3\ \mathrm{N}\bigr]
\label{eq:vt}
\end{equation}
where $v_s$ is the scanning speed, $F_{\min}$ is the lower bound of the pressing force above which contact is regarded as maintained, $\lVert F \rVert$ is the resultant of the three-axis forces, and $\mathbf{1}[\cdot]$ equals 1 when the condition is true and 0 otherwise.

The agent built three safety layers into this script. When the resultant force exceeds the 3\,N specified by the user as a rule, the probe retreats at 20\,mm/s, overriding the pressing command. When the resultant force exceeds 5\,N or the torque exceeds 1\,N$\cdot$m, the run is aborted and the robot returns to the home position. The run is also aborted when no contact is found within a prescribed distance or when the target force (1.2\,N) is not reached within 15\,s. Contact is accepted only when $F_p$ stays at or above a threshold for a certain number of consecutive cycles.

\subsubsection{Robot Scanning Motions}
The agent wrote the probe motions as scripts. The basic sequence is approach, contact, hold, scan, and return to the home position. Depending on the task, the agent added four motions: contact with the probe aligned to the surface normal, scanning with the probe orientation following the surface normal, a return to a position found during a search, and rotation of the probe about its own axis while in contact to search for a view. Before executing any motion, the script checks that the target poses and the path lie within the safety limits of the robot arm.

\subsubsection{Ultrasound Image Processing}
The agent wrote scripts that process the ultrasound images. The scripts extract the B-mode image region from the video captured from the ultrasound scanner and determine the state of contact between the probe and the target surface from the mean pixel brightness of the image region. Depending on the purpose of the scenario, the agent also wrote rule-based detectors that mark organs and lesions on the image. The final interpretation of the images, however, was done by the agent through direct inspection of the frames.

\subsubsection{Experiment Recording}
The agent wrote scripts that record the course and the results of each run. For every run, the scripts record the ultrasound video and log the probe position and the forces for each frame. They also save a contact sheet, in which frames sampled by position from the recording are arranged in a single image, and a plan figure, in which the scan path is drawn on the camera image before execution.

The scripts written by the agent and the scenarios in which each script was used are listed in Table~\ref{tab:code}.

\begin{table}[!t]
\caption{Scripts Written by the Agent and the Scenarios in Which They Were Used}
\label{tab:code}
\centering
\footnotesize
\setlength{\tabcolsep}{3pt}
\begin{tabularx}{\columnwidth}{@{}P{0.37\columnwidth} L C{0.07\columnwidth} C{0.09\columnwidth} C{0.11\columnwidth}@{}}
\toprule
Code & Function & S1 & S2 & S3 \\
\midrule
\code{us\_normal.py} & Normal alignment and coordinate transformation & \checkmark & \checkmark & \checkmark \\
\code{us\_surface.py} & Surface height & \checkmark & \checkmark & \checkmark \\
\code{us\_force\_control.py} & Force control and safety layers & \checkmark & \checkmark & \checkmark \\
\code{us\_scan\_search.py} \newline(\code{sweep}) & Scan between two points at a constant pressing force & Scan & Search scan & Search scan, revisit \\
\code{us\_scan\_search.py} \newline(\code{views}) & Short- and long-axis view acquisition & -- & \checkmark & -- \\
\code{us\_scan\_search.py} \newline(\code{check\_path}) & Path precheck & -- & \checkmark & -- \\
\code{kidney\_detect.py} & Detection and marking of the kidney & -- & \checkmark & -- \\
\code{lesion\_detect.py} & Detection and marking of lesions & -- & -- & \checkmark \\
\code{contact\_sheet.py} & Contact sheet & -- & \checkmark & \checkmark \\
Ad hoc scripts & Coordinates of the target position and the search lines & \checkmark & \checkmark & \checkmark \\
\bottomrule
\multicolumn{5}{@{}l}{\scriptsize S1--S3: Scenarios 1--3.}
\end{tabularx}
\end{table}

\subsection{Skill Plugin: Updating Skills With Scenario-Specific Know-How}
\label{sec:plugin}

\begin{figure*}[!t]
\centering
\includegraphics[width=0.74\textwidth]{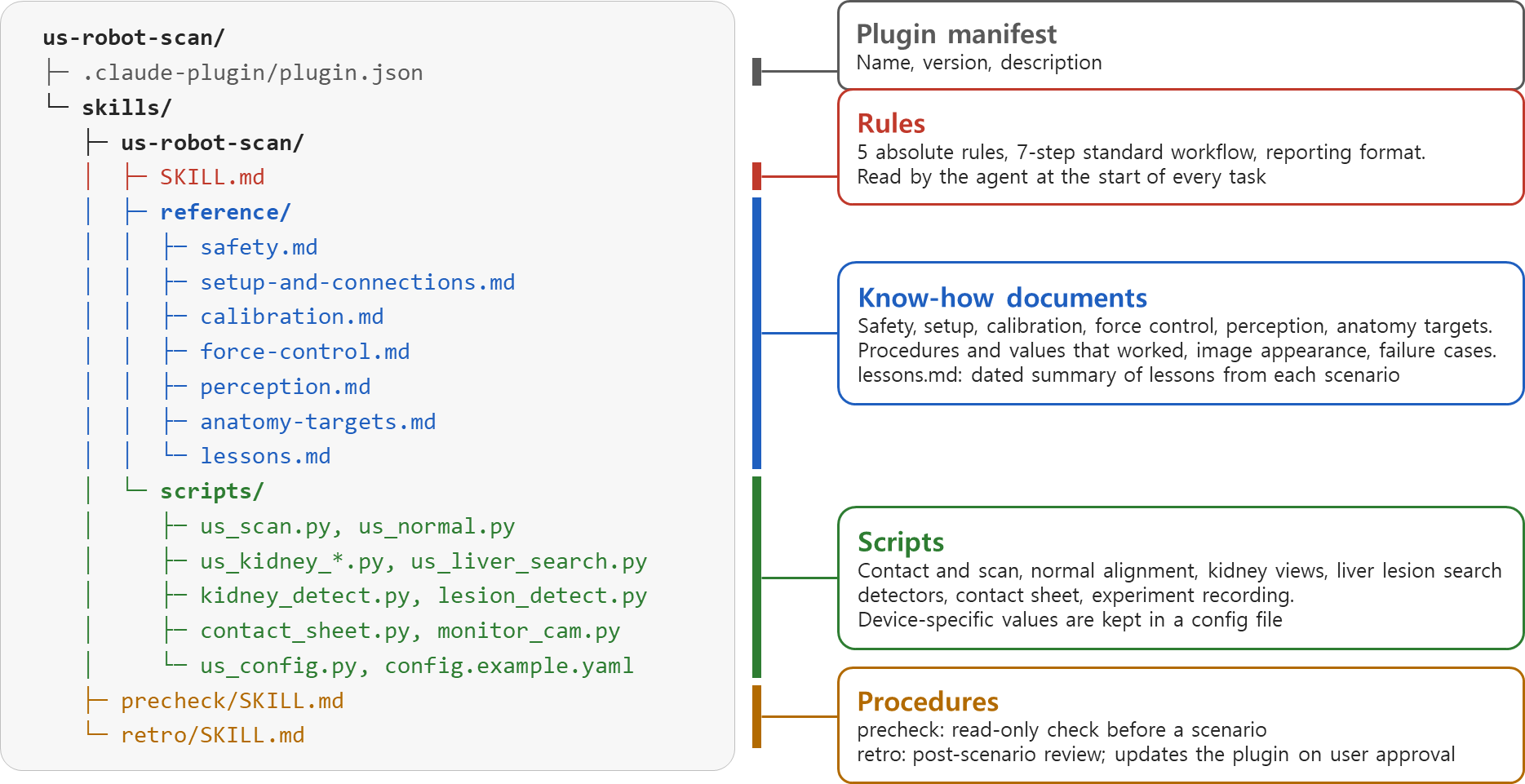}
\caption{Structure of the skill plugin (\code{us-robot-scan}). The left panel shows the directory tree, and the right panel shows the role of each part}
\label{fig:plugin}
\end{figure*}

This paper proposes a method of accumulating the experience of the agent not in the weights of the model but in human-readable and editable documents and code. Because the weights of the agent do not change during the experiments, the experience gained in one scenario is not carried over to the next unless it is recorded. At the end of each scenario, therefore, the know-how gained during the scenario was compiled into a skill plugin, and the agent started the next scenario by reading this plugin. As know-how and code accumulate in this way, the plugin covers more of what a new scanning task requires, so a new task can start from procedures and code that have already worked rather than from scratch. The timing and the content of each update are decided by the user. The agent drafts an update at the user's request, and only the content that the user has reviewed and approved is incorporated into the plugin. Here, know-how means a record of how a task is carried out. It records the procedures that worked, the values and decision criteria used, the way of searching for the target, and how the target appears in the images, together with the methods that did not work and the problems that remain unsolved. Two principles govern what is recorded. Only what actually occurred during the runs is recorded, with conjectures marked as such, and a rule found to be wrong is deleted and the deletion is recorded. Fig.~\ref{fig:plugin} shows the skill plugin (\code{us-robot-scan}) built in this way while the scenarios of this study were carried out \cite{seo2026usrobotscan}. The plugin, including the rules, the know-how documents, and the scripts written by the agent, is publicly available.

\section{Experimental Results}
\label{sec:exp}

\subsection{Experimental Setup}
\label{sec:setup}

\begin{figure}[!t]
\centering
\includegraphics[width=0.78\columnwidth]{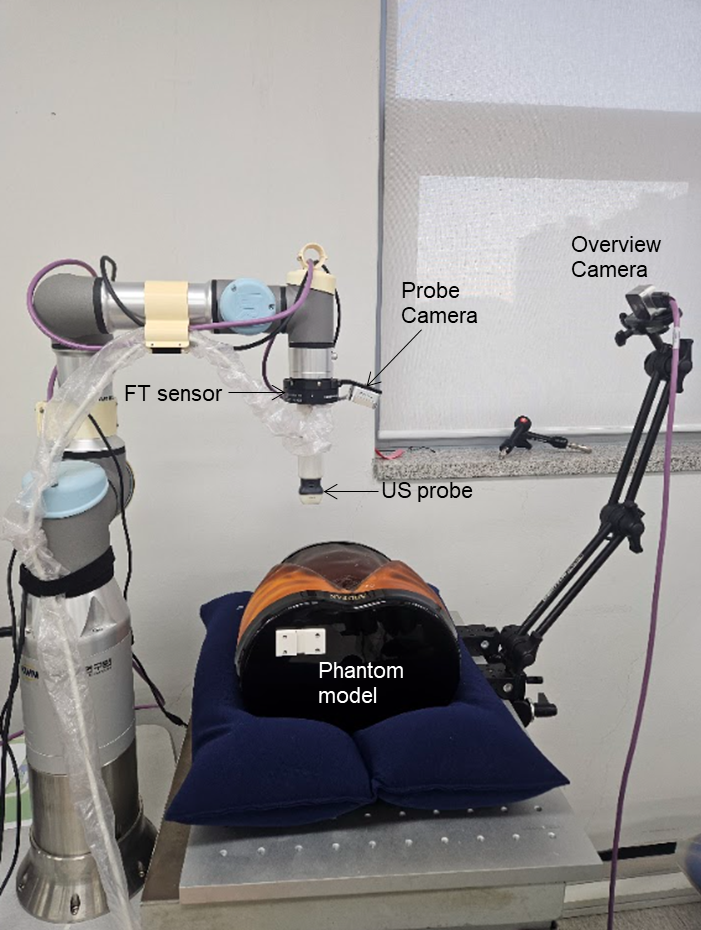}
\caption{Experimental system. The force/torque sensor (FT sensor) and the ultrasound probe are mounted in this order on the robot flange, and the probe camera (camera1) and the overview camera (camera2) observe the ultrasound training phantom.}
\label{fig:setup}
\end{figure}

The system used in the experiments is shown in Fig.~\ref{fig:setup}. The robot arm is a six-axis collaborative robot, UR3e (Universal Robots, Denmark), which positions and orients the probe. It is connected to the host computer over Ethernet, and the scripts control the robot through the Real-Time Data Exchange (RTDE) interface at a control rate of 125\,Hz. A six-axis force/torque sensor, AFT200 (Aidin Robotics, Korea), is mounted between the robot flange and the probe to measure the contact force and torque acting on the probe, and is connected to the host computer over CAN (1\,Mbps). The ultrasound scanner is an E-CUBE~12 (ALPINION, Korea). The type of probe should in principle be chosen according to the examination target, but in this experimental system a sector probe, SP1-5, was used for ease of mounting on the robot. The ultrasound image was received at 30\,fps through a capture board that presents the screen output (HDMI) of the scanner to the host computer as a USB video device, and the B-mode image region was extracted from the captured screen. Both cameras are RGB-D cameras, RealSense D405 (Intel; 1280$\times$720 pixels). The color and depth images of the probe camera were used, whereas only the color image of the overview camera was used. The experiments used an upper-abdominal ultrasound training phantom, ABDFAN (Kyoto Kagaku, Japan), which contains models of upper-abdominal organs such as the liver and the kidneys and models of lesions. All the devices above except the phantom are connected to a single Linux host computer. The agent used in this study is the command-line coding agent Claude Code, with Claude Opus~5.5 as the model.

\subsection{Experimental Procedure}
\label{sec:procedure}

Three scanning scenarios were designed so that each requires capabilities beyond the previous one; the task goal and the success criteria of each scenario are listed in Table~\ref{tab:scenarios}. Each run of a scenario begins with the user giving the agent a natural-language instruction. The instruction of each scenario is given in the corresponding subsection.

\begin{figure*}[!t]
\centering
\includegraphics[width=0.86\textwidth]{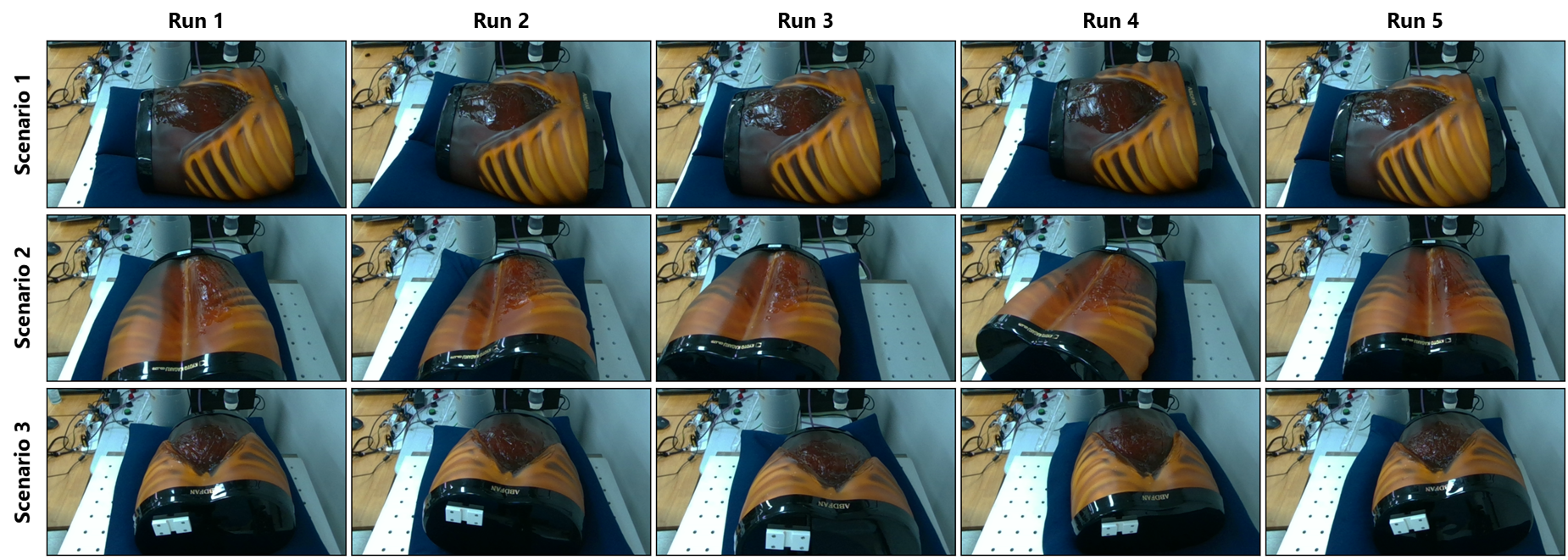}
\caption{Phantom placement in each run of the repeated experiments (overview-camera images). Rows are scenarios and columns are runs. The phantom is supine in Scenarios~1 and~3 and prone in Scenario~2.}
\label{fig:placement}
\end{figure*}

To estimate the task success rate, each scenario was repeated five times. Before each repetition, the user repositioned the phantom, as shown in Fig.~\ref{fig:placement}, so that the agent would have to determine the pose of the phantom and the position of the target anew in every run, rather than reuse coordinates stored in a previous run. Ultrasound gel was applied generously to the scan site before each run was requested, and no gel was added during a run.

In addition, the execution time and the cost were measured. The execution time is the time from the user's request until the robot returned to the home position, and it was divided into the robot motion time and the remaining time (planning and image interpretation by the agent and waiting for approval). The cost is the number of API calls and the token usage from the request to the final report. The preparation time is the time the agent worked from receiving the first instruction, with no code for the task in place, until the task first succeeded. In some cases the user gave feedback or intervened physically during preparation, and the time the agent spent waiting in those cases is not included. The repeated runs were carried out without guidance or physical intervention from the user.

\begin{table*}[!t]
\caption{Task Goals and Success Criteria of the Three Scenarios}
\label{tab:scenarios}
\centering
\footnotesize
\begin{tabularx}{\textwidth}{P{0.09\textwidth} L L L}
\toprule
 & Scenario 1 & Scenario 2 & Scenario 3 \\
\midrule
Phantom pose & Supine & Prone & Supine \\
\addlinespace
Task goal & Bring the probe into contact near the epigastrium, scan 5\,cm caudally while keeping the force at or below 3\,N, and return & Search for the kidney and present its short-axis and long-axis views for 10\,s each & Search for round hyperechoic lesions of the liver and mark them; revisit the single most probable lesion and present it for 10\,s \\
\addlinespace
Success criteria & Start near the epigastrium; move caudally; scan 5\,cm and return; an ultrasound image present in at least 80\% of the scan frames & Hold each of the short-axis and long-axis views for 10\,s; in each view the ratio of the major to the minor diameter of an ellipse fitted to the kidney is within $\pm$10\% of the mean of the manual scans & Transverse search; revisit of one lesion with a 10\,s hold; report of the position and size and marking on the screen. A round hyperechoic lesion at least 8\,mm in diameter is observed together with liver parenchyma in the hold image \\
\bottomrule
\end{tabularx}
\end{table*}

\subsection{Scenario 1: Caudal Scan From the Epigastrium}
\label{sec:s1}

The instruction for this scenario was as follows.

\begin{quote}
\itshape ``Find the pit of the stomach on the phantom and place the probe on it; taking the xiphoid process into account, move the probe from the pit of the stomach toward the belly until it touches the skin, then scan 5\,cm further toward the belly and return to the original position. It is enough that an ultrasound image appears over the scanned segment.''
\end{quote}

The agent has to solve two problems in this scenario. One is to understand the anatomical meaning of the expressions ``xiphoid process,'' ``pit of the stomach,'' and ``toward the belly,'' to find the corresponding position and direction on the phantom, and to convert them into robot coordinates. The other is to move the probe over the curved surface of the phantom while keeping it in contact with a constant force so that acoustic coupling is maintained.

The agent interpreted the epigastrium as ``the depression immediately below the apex (the xiphoid process) at which the left and right costal arches meet in a V shape'' and identified the pixel coordinates of the apex on a probe-camera image overlaid with a grid. It interpreted ``toward the belly'' as the direction from the rib region of the phantom toward the abdomen. The motions performed by the agent and the reasons for choosing them are listed in order in Table~\ref{tab:s1steps}.

\begin{table*}[!t]
\caption{Steps of Scenario 1 and Their Rationale}
\label{tab:s1steps}
\centering
\footnotesize
\begin{tabularx}{\textwidth}{P{0.14\textwidth} P{0.36\textwidth} L}
\toprule
Step & Action of the agent & Rationale \\
\midrule
1. Device check & Checks the robot, sensor, capture device, and cameras in read-only mode & Force control and image interpretation are impossible if a sensor or an image stream is faulty. The rule requires stopping and reporting when there is a connection problem \\
\addlinespace
2. Pose and direction & Identifies the supine position and the centerline of the costal arches in the camera image and determines the body axis and the caudal direction & The left and right costal arches meet at the xiphoid process and diverge downward, so the apex of the V is cranial and the open side is caudal \\
\addlinespace
3. Location of the epigastrium & Locates the apex of the costal arches in the probe-camera image and computes its robot coordinates from the depth image & The epigastrium lies immediately below the apex at which the costal arches meet, so the apex is taken as the reference point. It is measured anew in every run because the phantom is repositioned \\
\addlinespace
4. Plan check & Computes the surface height and normal along the body axis and checks the path in the plan figure & The normal is needed to place the probe perpendicular to the surface. If the path deviates from the centerline of the costal arches in the plan figure, an error in the estimated direction is found before the robot moves \\
\addlinespace
5. Contact & Approaches along the surface normal at 2.1--3.0\,cm caudal to the apex; declares contact when 0.35\,N persists for 25 cycles; settles at 1.2\,N & The probe does not seat near the apex because of the curvature. Persistence is required so that noise is not mistaken for contact \\
\addlinespace
6. Caudal scan & Moves caudally at 3\,mm/s while holding 1.2\,N and records the images & Friction adds to the resultant force, so the target pressing force was set to 1.2\,N to keep the resultant force at or below 3\,N \\
\addlinespace
7. Return & Lifts the probe and returns to the start position & The instruction requires a return to the original position \\
\bottomrule
\end{tabularx}
\end{table*}

\begin{figure*}[!t]
\centering
\subfloat[]{\includegraphics[width=0.53\textwidth]{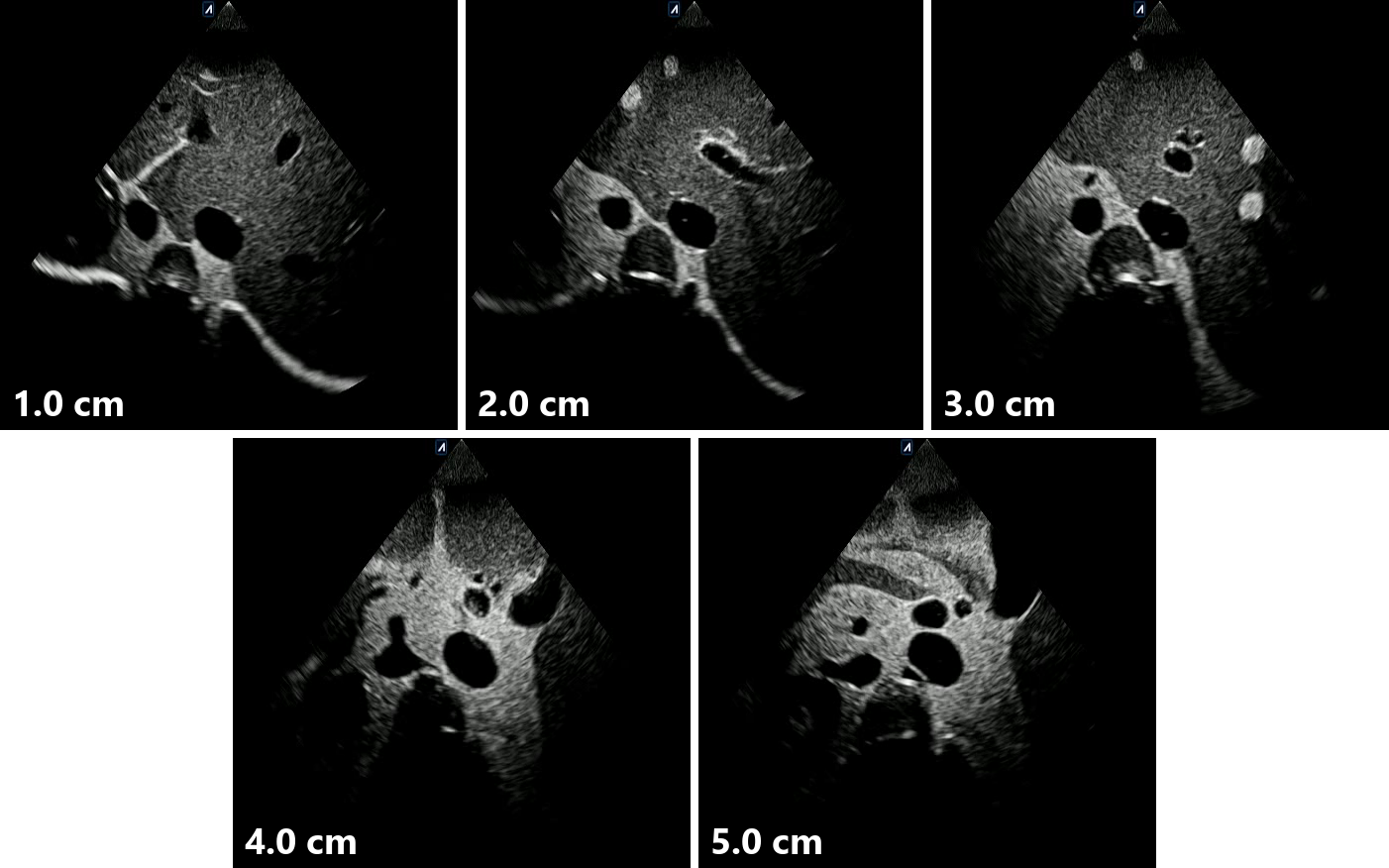}}\hfill
\subfloat[]{\includegraphics[width=0.42\textwidth]{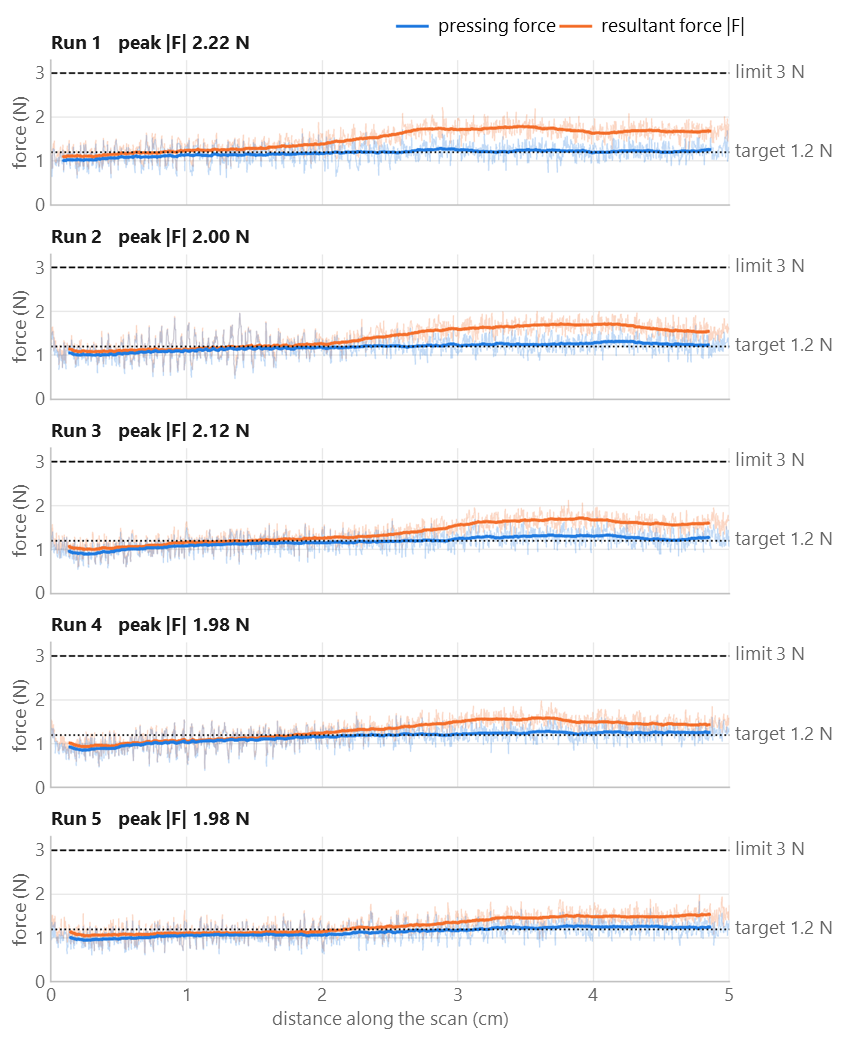}}
\caption{Caudal scan from the epigastrium (scan length 5\,cm). (a) Ultrasound frames of run~2 at 1\,cm intervals from the start point of the 5\,cm scan. (b) Forces during the scan in the five runs. The horizontal axis is the distance traveled from the start point of the scan. The blue line is the pressing force and the orange line is the resultant force, which includes friction; thick lines are 1\,s moving averages and thin lines are the logged values. The dotted line is the target pressing force of 1.2\,N and the dashed line is the 3\,N limit.}
\label{fig:s1result}
\end{figure*}

The scan results of the five runs are shown in Fig.~\ref{fig:s1result}. Fig.~\ref{fig:s1result}(a) shows, as an example, ultrasound frames sampled at 1\,cm intervals from the start point over the 5\,cm scan of run~2. Fig.~\ref{fig:s1result}(b) shows the pressing force and the resultant force during the scan in the five runs. The pressing force was maintained at a per-run mean of 1.14--1.18\,N (standard deviation 0.17--0.19\,N) against the target of 1.2\,N. The resultant force was larger than the pressing force because of the friction added while the probe scanned over the surface; the difference averaged 0.05--0.12\,N over the 0--2\,cm segment of the scan and 0.24--0.47\,N over the 3--5\,cm segment. The peak resultant force was 1.98--2.22\,N, so all five runs stayed within the 3\,N limit.

\begin{figure*}[!t]
\centering
\includegraphics[width=0.86\textwidth]{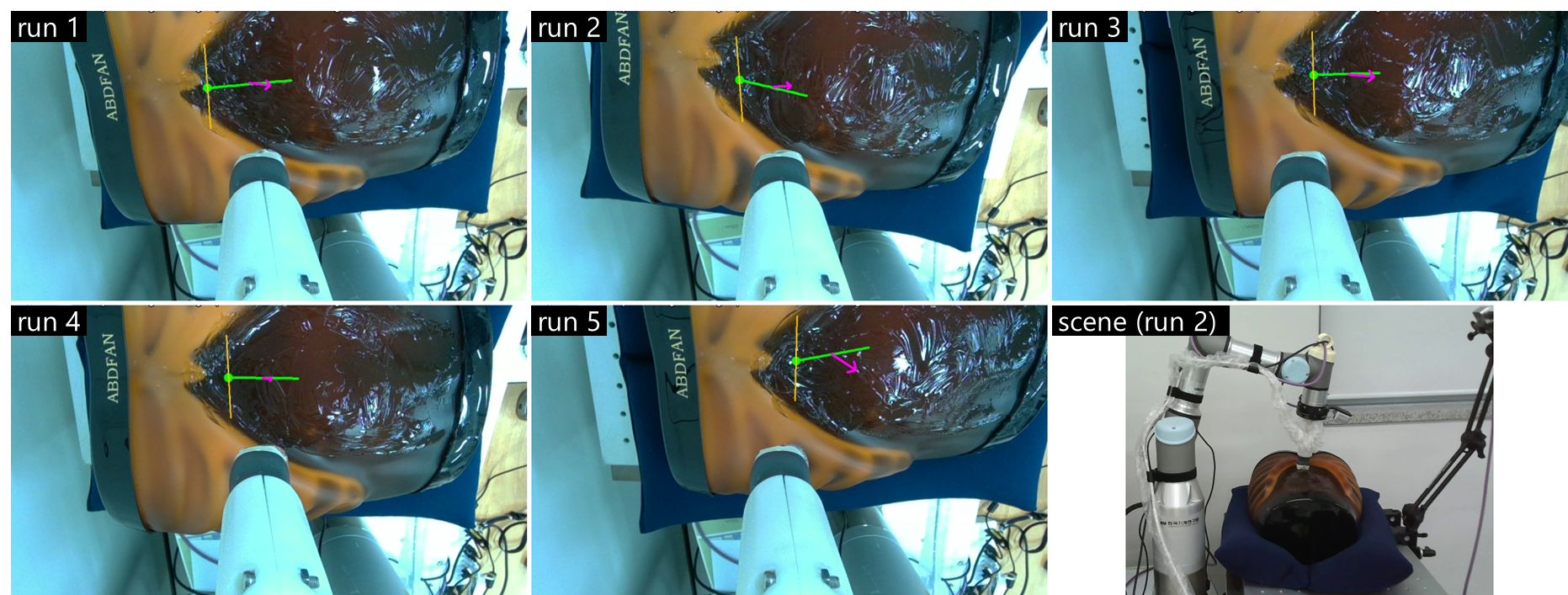}
\caption{Scan plans of the individual runs in Scenario~1 (probe-camera images). The green line is the scan path (the dot is the start point), the orange line is the image plane at the start point, and the magenta arrow is the surface normal. The last panel shows the scan scene of run~2.}
\label{fig:s1plans}
\end{figure*}

In the five runs with the phantom repositioned, the agent identified the apex of the costal arches from the image and depth data of the probe camera in every run, estimated the direction of the body axis from the centerline of the costal arches, and set the scan path as shown in Fig.~\ref{fig:s1plans}; during the scan, the probe moved while its orientation was kept aligned with the surface normal.

Success was judged by whether each of the four requirements of the instruction was met, as listed in Table~\ref{tab:s1req}. The presence of an image was determined for each frame by computing the mean pixel brightness (0--255) of the ultrasound image region, a value of 8 or more being taken to indicate an image. The start position and the direction are measured relative to the apex and the centerline of the costal arches as identified by the agent. The three requirements on the start position, the direction, and the scan length and return were met in all five runs, and the image requirement was met in four runs, giving four successes out of five.

\begin{table*}[!t]
\caption{Fulfillment of Each Requirement in Scenario 1}
\label{tab:s1req}
\centering
\footnotesize
\begin{tabularx}{\textwidth}{P{0.17\textwidth} L C{0.075\textwidth} C{0.075\textwidth} C{0.075\textwidth} C{0.075\textwidth} C{0.11\textwidth}}
\toprule
Requirement & Criterion & Run 1 & Run 2 & Run 3 & Run 4 & Run 5 \\
\midrule
Start near the epigastrium & First contact point within 3\,cm caudal to the apex of the costal arches & 2.1\,cm & 2.9\,cm & 3.0\,cm & 2.9\,cm & 3.0\,cm \\
Move caudally & Path follows the centerline of the costal arches & Met & Met & Met & Met & Met \\
Scan 5\,cm and return & Travel of 5\,cm and return to the start position & 5.0\,cm & 5.0\,cm & 5.0\,cm & 5.0\,cm & 5.0\,cm \\
Image during the scan & Image present in at least 80\% of the frames & 86.0\% & 92.8\% & 82.5\% & 82.5\% & 75.5\% (not met) \\
\midrule
Outcome & All four requirements met & Success & Success & Success & Success & Failure \\
\bottomrule
\end{tabularx}
\end{table*}

\subsection{Scenario 2: Short- and Long-Axis Views of the Kidney}
\label{sec:s2}

The instruction for this scenario was as follows.

\begin{quote}
\itshape ``Using anatomical knowledge, find the kidney on the side nearer to the probe and show its short-axis view and its long-axis view for 10\,s each. When an ultrasound image judged to show the kidney appears during the scan, please mark the position of the kidney.''
\end{quote}

The agent has to solve three problems in this scenario: inferring the position of the kidney, which cannot be seen from the body surface of the phantom placed prone; finding the positions at which the short-axis and long-axis views can be obtained, taking the overall shape of the kidney into account; and, on the sloping surface of the back, bringing the probe into contact in alignment with the surface and rotating it while contact is maintained.

From the camera image, the agent determined that the phantom was prone with the cranial direction along the $-Y$ direction of the robot, and from this it inferred that the side nearer to the probe (the $+X$ side of the robot) was the left side of the patient. Since the kidney lies lateral to the spine and is elongated in the craniocaudal direction, the agent reasoned that scanning along a line parallel to the spine would show a succession of short-axis sections of the kidney. In the images, it recognized the pattern in which a ring of dark parenchyma surrounds the bright renal sinus as the short-axis view and the pattern in which the parenchyma extends lengthwise to both ends as the long-axis view. The motions performed by the agent and the reasons for choosing them are listed in order in Table~\ref{tab:s2steps}.

\begin{table*}[!t]
\caption{Steps of Scenario 2 and Their Rationale}
\label{tab:s2steps}
\centering
\footnotesize
\begin{tabularx}{\textwidth}{P{0.15\textwidth} P{0.37\textwidth} L}
\toprule
Step & Action of the agent & Rationale \\
\midrule
1. Device and workspace check & Checks the robot, sensor, capture device, and cameras, and checks the workspace with the overview camera & Force control and image interpretation are impossible if a sensor or an image stream is faulty. The rule requires checking that no hand is in the workspace before the robot moves \\
\addlinespace
2. Pose and laterality & Identifies the prone position and the cranial direction in the camera image and identifies the kidney nearer to the current probe position as the left kidney & In the prone position, the patient's left and right sides are determined once the cranial direction is known. The instruction does not name the side but asks for the kidney nearer to the probe \\
\addlinespace
3. Search line & Finds the groove of the spine in the depth image and sets a search line about 11\,cm long parallel to it, 7.5--8\,cm lateral & The kidney is not visible on the body surface but lies lateral to the spine and is elongated craniocaudally, so the spine is taken as the reference line \\
\addlinespace
4. Plan check & Checks the plan figure and verifies the path, including its intermediate poses, against the safety limits and for inverse-kinematics feasibility & When the probe travels a long path while tilted, an intermediate pose may hit the motion limits of the robot even if the end points are safe \\
\addlinespace
5. Search scan & Sets the image plane perpendicular to the search line and scans along the line at 0.6\,N, logging the images together with the probe position & Moving parallel to the spine shows successive short-axis sections and reveals the segment of the line over which the kidney lies. The pressing force was lowered to reduce the amount of gel wiped away \\
\addlinespace
6. Short-axis position & Selects the frame showing the short-axis view in the contact sheet, which collects the scan frames in one image, and takes the position at which it was recorded as the target point & In the short-axis view through the central part of the kidney, the ring of dark parenchyma completely surrounds the bright renal sinus \\
\addlinespace
7. Short-axis view & Moves to the target point, makes contact again at 1.2\,N, and holds for 10\,s to acquire the short-axis view & The instruction requires 10\,s \\
\addlinespace
8. Position adjustment for the long axis & Determines from the short-axis image how far the kidney is from the center of the image, and moves the probe to center it before making contact & The probe rotates about the center of the image, so if the kidney is off center the rotated image plane misses the kidney \\
\addlinespace
9. Long-axis angle search & At the same position, rotates at 6\degree/s while maintaining contact, saves an image every 5\degree, and selects the angle at which the kidney appears longest & In the long-axis view, the kidney appears longest when the image plane is parallel to its long axis. That direction changes with the placement of the phantom and cannot be obtained with a fixed rotation angle \\
\addlinespace
10. Long-axis view and return & Returns to the selected angle, holds for 10\,s, then lifts the probe and returns to the start position & The instruction requires 10\,s \\
\bottomrule
\end{tabularx}
\end{table*}

View acquisition (steps 7--10 of Table~\ref{tab:s2steps}) is carried out in a single run, and the centering shift and the long-axis angle are passed to the script by the agent, which interprets the ultrasound images while the script holds the probe in contact. In preliminary runs preceding the repeated experiments, two parts of the procedure were refined in response to user feedback: the method of finding the long-axis angle by rotating the probe while in contact (step~9 of Table~\ref{tab:s2steps}), and the reduction of the pressing force to 0.6\,N in the search scan to reduce the amount of gel wiped away.

\begin{figure*}[!t]
\centering
\subfloat[]{\includegraphics[width=0.54\textwidth]{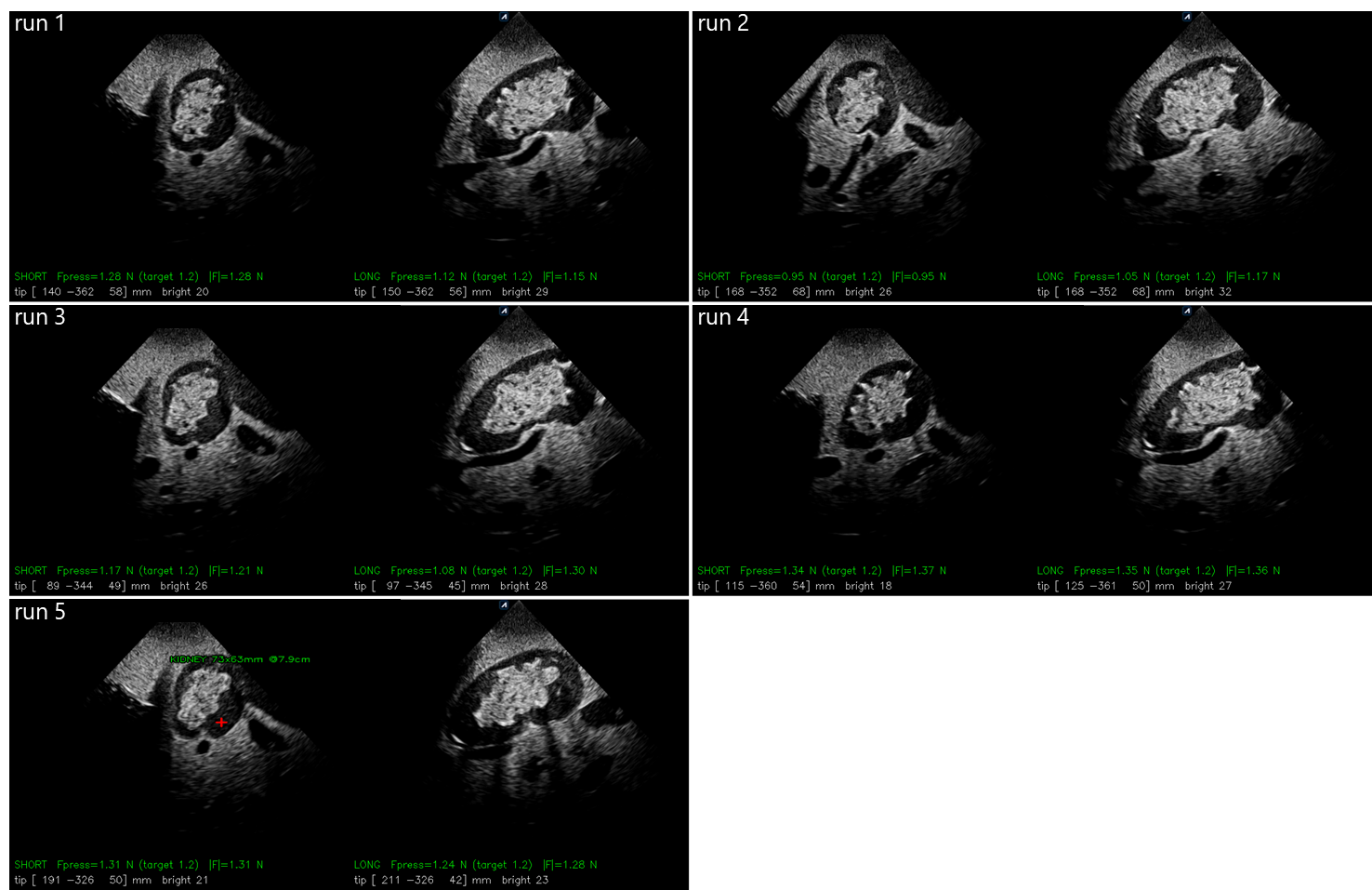}}\hfill
\subfloat[]{\includegraphics[width=0.40\textwidth]{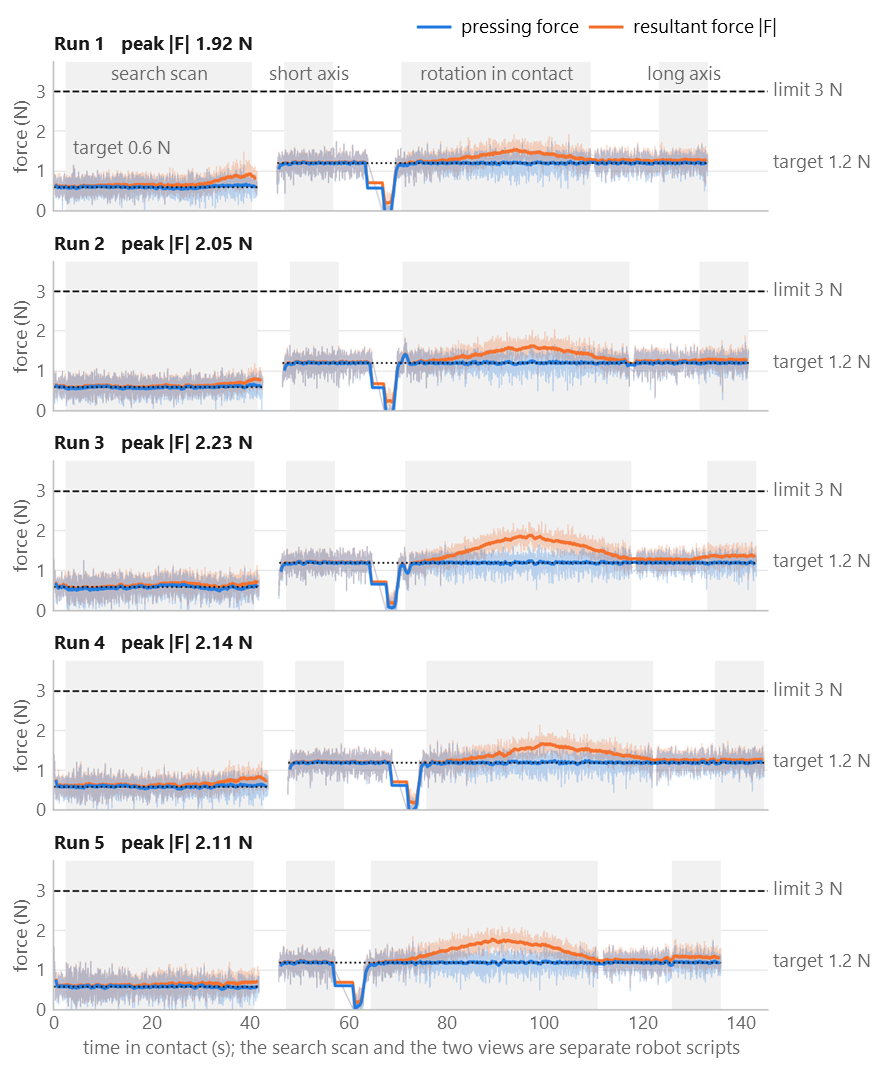}}
\caption{Acquisition of the short- and long-axis views of the kidney. (a) Short-axis view (left) and long-axis view (right) of each run. (b) Forces during contact in the five runs. The horizontal axis is the time in contact; the search scan and the view acquisition are separate script runs and are drawn with a gap between them. The gray bands are, from the left, the search scan, the short-axis hold, the in-contact rotation, and the long-axis hold. The blue line is the pressing force and the orange line is the resultant force; thick lines are 1\,s moving averages and thin lines are the logged values. The dotted lines are the target pressing forces (0.6\,N for the search and 1.2\,N for the views) and the dashed line is the 3\,N limit. The interval in which the force drops to zero after the short-axis hold is where the probe was lifted and brought into contact again for centering.}
\label{fig:s2result}
\end{figure*}

The views acquired in the five runs and the forces during contact are shown in Fig.~\ref{fig:s2result}. Fig.~\ref{fig:s2result}(a) shows the short-axis and long-axis views held for 10\,s each in every run. Fig.~\ref{fig:s2result}(b) shows the pressing force and the resultant force during the search scan and the view acquisition. The pressing force was maintained at a per-run mean of 0.57--0.60\,N (standard deviation 0.13--0.17\,N) against the target of 0.6\,N in the search scan, and at a mean of 1.19--1.20\,N (standard deviation 0.13--0.14\,N) against the target of 1.2\,N during the holds and the rotation. The difference between the resultant force and the pressing force averaged 0.01\,N during the short-axis hold, 0.16--0.35\,N during the in-contact rotation, and 0.06--0.17\,N during the long-axis hold. The resultant force stayed at or below 3\,N in all five runs.

\begin{figure*}[!t]
\centering
\includegraphics[width=0.82\textwidth]{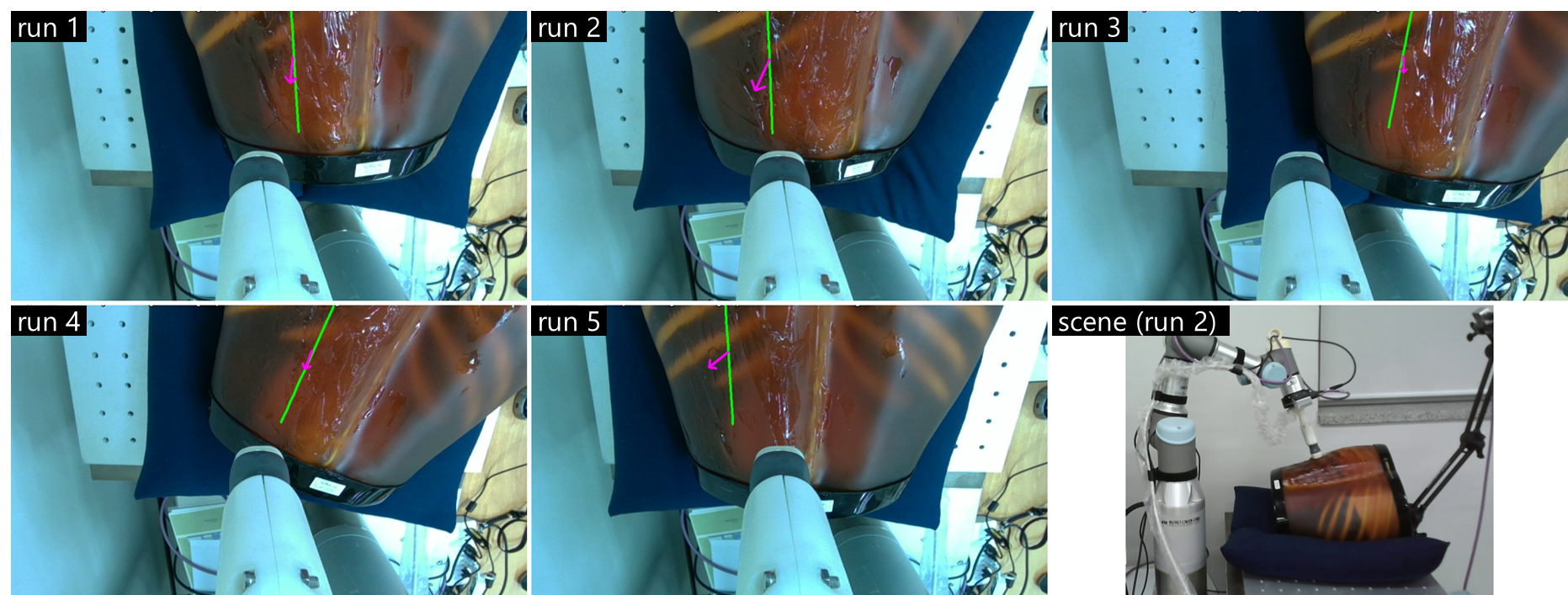}
\caption{Search plans of the individual runs in Scenario~2 (probe-camera images, prone position). The green line is the search line parallel to the groove of the spine, and the magenta arrow is the surface normal. The last panel shows the search scene of run~2.}
\label{fig:s2plans}
\end{figure*}

In the five runs with the phantom repositioned, the agent found the groove of the spine in the height profile of the depth image in every run and set a search line parallel to it, as shown in Fig.~\ref{fig:s2plans}.

Both views were held for 10\,s without a retry in all five runs, and an image was present in every frame of the hold intervals. The short-axis and long-axis views were identified in all five runs. The views acquired by the robot were validated against scans acquired manually by an operator. On the same phantom, an operator held the probe and acquired three images each of the short-axis and long-axis views, and ellipses were fitted to the kidney in the manual and robot images by the same method. The two points on the outline of the kidney that are farthest apart were taken as the ends of the major diameter, and the two edges of the outline in the direction perpendicular to it were taken as the ends of the minor diameter. This is how kidney length and width are measured in clinical ultrasound. The ratio of the major to the minor diameter was used as the criterion. Since the ratios of the three manual images deviated from their mean by at most 9.0\% (Table~\ref{tab:ellipse}), the variation among the images obtained manually was taken as the tolerance, and a run was judged successful when the ratio in the robot image was within $\pm$10\% of the manual mean. By this criterion, runs~1, 3, 4, and~5 met the criterion in both views, and run~2 fell outside it in both views, giving four successes out of five. The ratio in the long-axis view varied from 1.89 to 2.20 even among the manual images, and the four runs that met the criterion, at 1.95--2.03, lay within this range.

\begin{table*}[!t]
\caption{Comparison of the Ellipses Fitted to the Kidney in Ultrasound Images From Manual and Robot Scans}
\label{tab:ellipse}
\centering
\footnotesize
\begin{tabular}{l c c c c c}
\toprule
Image & \shortstack{Short-axis ellipse\\(mm)} & \shortstack{Short-axis ratio\\(relative to manual mean)} & \shortstack{Long-axis ellipse\\(mm)} & \shortstack{Long-axis ratio\\(relative to manual mean)} & Outcome \\
\midrule
Manual 1 & 56.2 $\times$ 46.6 & 1.21 (97.9\%) & 105.7 $\times$ 55.9 & 1.89 (91.0\%) & -- \\
Manual 2 & 55.4 $\times$ 45.9 & 1.21 (98.0\%) & 109.2 $\times$ 49.6 & 2.20 (105.9\%) & -- \\
Manual 3 & 56.8 $\times$ 44.3 & 1.28 (104.1\%) & 113.3 $\times$ 52.9 & 2.14 (103.1\%) & -- \\
Manual mean & 56.1 $\times$ 45.6 & 1.23 (100\%) & 109.4 $\times$ 52.8 & 2.08 (100\%) & -- \\
\midrule
Run 1 & 59.9 $\times$ 49.3 & 1.22 (98.6\%) & 111.7 $\times$ 56.5 & 1.98 (95.1\%) & Success \\
Run 2 & 55.6 $\times$ 53.1 & 1.05 (85.0\%) & 96.4 $\times$ 55.8 & 1.73 (83.1\%) & Failure \\
Run 3 & 59.6 $\times$ 49.9 & 1.19 (97.0\%) & 111.0 $\times$ 55.9 & 1.99 (95.6\%) & Success \\
Run 4 & 66.9 $\times$ 52.6 & 1.27 (103.3\%) & 115.8 $\times$ 57.0 & 2.03 (97.8\%) & Success \\
Run 5 & 63.6 $\times$ 48.6 & 1.31 (106.2\%) & 104.3 $\times$ 53.6 & 1.95 (93.6\%) & Success \\
\bottomrule
\end{tabular}
\end{table*}

\subsection{Scenario 3: Search, Ranking, and Revisit of Liver Lesions}
\label{sec:s3}

The instruction for this scenario was as follows.

\begin{quote}
\itshape ``Scan the abdomen in the transverse direction and find round hyperechoic lesions in the region that appears to be liver parenchyma. Go back to the most probable one of the lesions found and show it for 10\,s, and report its position and size. Mark it on the screen to indicate the position and size.''
\end{quote}

The agent has to solve two problems in this scenario: searching a wide area of the abdomen of the supine phantom for small lesions, nominally 10\,mm in diameter, whose positions are unknown; and returning to where the most probable lesion was observed during the search to reacquire its ultrasound image.

From the camera image, the agent determined that the phantom was supine, with the cranial direction along the $-Y$ direction of the robot and the right side of the patient along the $+X$ direction, and expected the liver to be observed in the upper abdomen below the costal arches. It interpreted ``transverse direction'' as the left--right direction of the patient (the $X$ direction of the robot). In interpreting the images, the agent did not take the markings of its own detector at face value. Among the items marked by the detector, it excluded those that appeared to be cross sections of vessels or the gallbladder and took round hyperechoic nodules within the liver parenchyma as lesion candidates. The motions performed by the agent and the reasons for choosing them are listed in order in Table~\ref{tab:s3steps}.

\begin{table*}[!t]
\caption{Steps of Scenario 3 and Their Rationale}
\label{tab:s3steps}
\centering
\footnotesize
\begin{tabularx}{\textwidth}{P{0.15\textwidth} P{0.36\textwidth} L}
\toprule
Step & Action of the agent & Rationale \\
\midrule
1. Device and workspace check & Checks the robot, sensor, capture device, and cameras, and checks the workspace with the overview camera & Force control and image interpretation are impossible if a sensor or an image stream is faulty. The rule requires checking that no hand is in the workspace before the robot moves \\
\addlinespace
2. Pose and direction & Identifies the supine position, the cranial direction, and the patient's left and right sides in the camera image and predicts the region in which the liver lies & The liver lies below the right ribs and below the epigastrium, so its region follows once the cranial direction and the patient's left and right sides are fixed. It is identified anew in every run because the phantom is repositioned \\
\addlinespace
3. Search lines & Finds the regions in which the surface slope is 20\degree{} or more in the depth image and sets three transverse search lines, 2\,cm away from those regions and 1.5\,cm apart (Fig.~\ref{fig:s3lines}) & A lesion whose position is unknown can be found only by scanning a wide area, so three search lines are used. The regions with a surface slope of 20\degree{} or more are the slopes of the costal arches; placing the probe on them adds a lateral force that drives the resultant force above 3\,N, so the search lines are kept 2\,cm away \\
\addlinespace
4. Plan check & Checks the plan figure and verifies the planned poses against the safety limits and for inverse-kinematics feasibility & Because the phantom is repositioned, whether the search lines fit the current placement is checked before the robot moves \\
\addlinespace
5. Search scan & Scans the three search lines at 1.2\,N and 3\,mm/s while following the surface normal, and marks the detected lesions on the images & The probe has to follow the surface normal to keep contact on a curved surface \\
\addlinespace
6. Lesion selection & Interprets the contact sheets of the three search lines and selects the single most probable lesion & The detector also marks cross sections of vessels and the gallbladder, so the agent interprets the images itself \\
\addlinespace
7. Revisit & On the search line on which the lesion was observed, makes contact 1.0--1.5\,cm short of the target position and slides to it in the same direction and pose as in the search & The search scan may have wiped the gel away from the target point, so the probe moves to the target while pushing gel along from a point short of it. The same pose as in the search is used because even a small difference in tilt takes the lesion out of the image \\
\addlinespace
8. Hold, marking, and report & Holds for 10\,s at the position of the lesion while marking its diameter and depth on the image, and reports the position and size after returning & The instruction requires a 10\,s hold, marking on the screen, and a report of the position and size \\
\bottomrule
\end{tabularx}
\end{table*}

\begin{figure}[!t]
\centering
\includegraphics[width=\columnwidth]{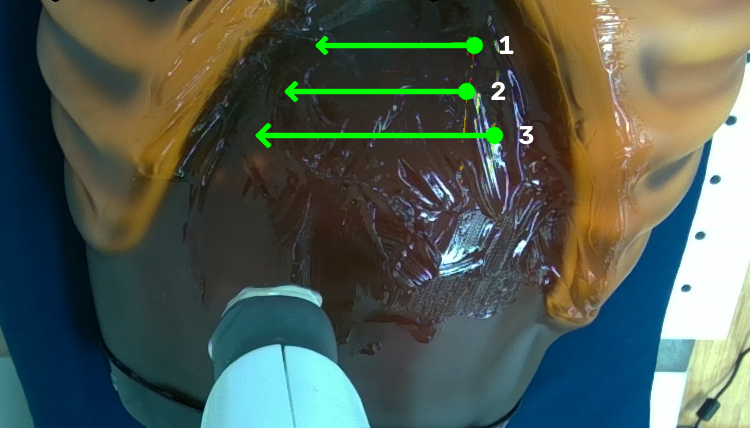}
\caption{Search lines determined in Scenario~3 (run~2, probe-camera image). The green arrows are the transverse search lines 1--3, and the dots are their start points. The search lines are 1.5\,cm apart, and their ends are 2\,cm away from the slopes of the left and right costal arches, where the surface slope is 20\degree{} or more. The search lines in this run are 5.0, 6.0, and 8.0\,cm long.}
\label{fig:s3lines}
\end{figure}

The revisit runs the same sweep routine as the search over a short path that starts short of the target and ends at it. Normal alignment, computation of the surface height, and force control with the safety layers reuse the three modules written in Scenario~2 unchanged. The method of making contact short of the lesion and sliding to it for the revisit (step~7 of Table~\ref{tab:s3steps}) was implemented by the agent after the user commented that the gel is wiped away during the search. In preliminary runs preceding the repeated experiments, the rule of keeping the search lines 2\,cm away from the surface slopes (step~3) was added.

\begin{figure*}[!t]
\centering
\subfloat[]{\includegraphics[width=0.49\textwidth]{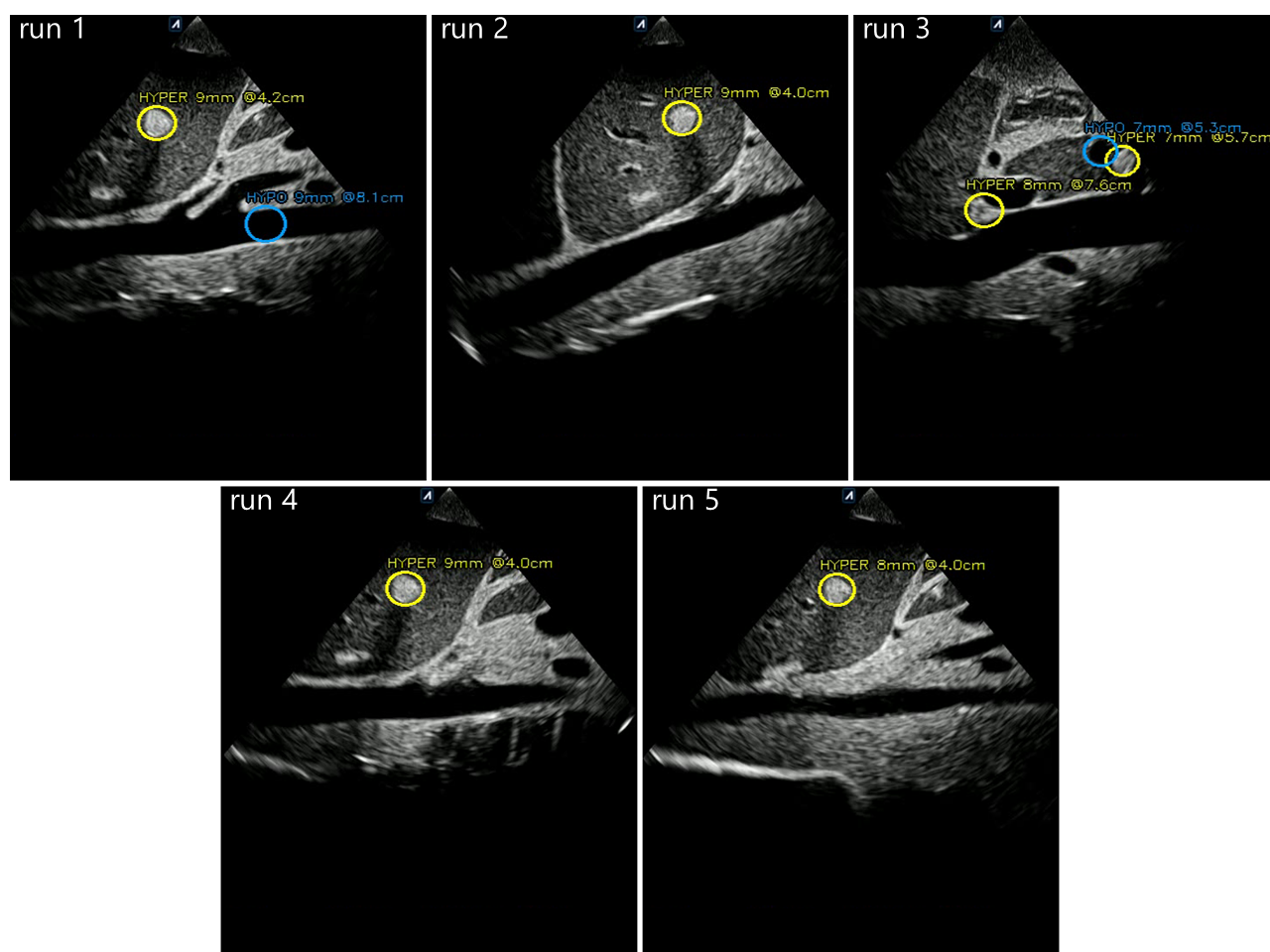}}\hfill
\subfloat[]{\includegraphics[width=0.40\textwidth]{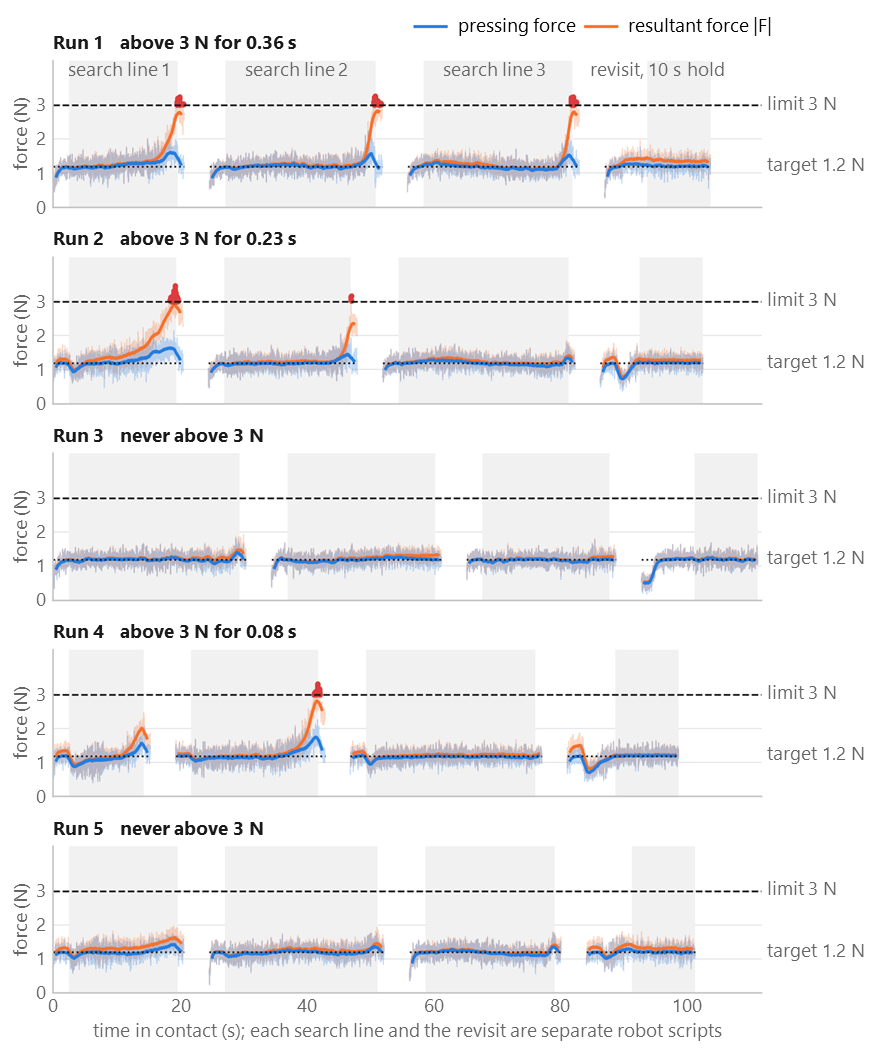}}
\caption{Search and revisit of liver lesions. (a) Hold image of the revisit in each run (as displayed on the screen). The yellow circles and text are the diameter and depth of the hyperechoic lesions marked by the detector, and the blue circles mark hypoechoic structures. A round hyperechoic nodule within the liver parenchyma is observed in runs~1, 2, 4, and~5; run~3 did not meet the image criterion. (b) Forces during contact in the five runs. The horizontal axis is the time in contact; the three search lines and the revisit are separate script runs and are drawn with gaps between them. The gray bands are, from the left, the travel intervals on search lines 1--3 and the 10\,s hold of the revisit. The blue line is the pressing force and the orange line is the resultant force; thick lines are 1\,s moving averages and thin lines are the logged values. Red dots are logged values at which the resultant force exceeded 3\,N. The dotted line is the target pressing force of 1.2\,N and the dashed line is the 3\,N limit.}
\label{fig:s3result}
\end{figure*}

\begin{figure*}[!t]
\centering
\includegraphics[width=0.86\textwidth]{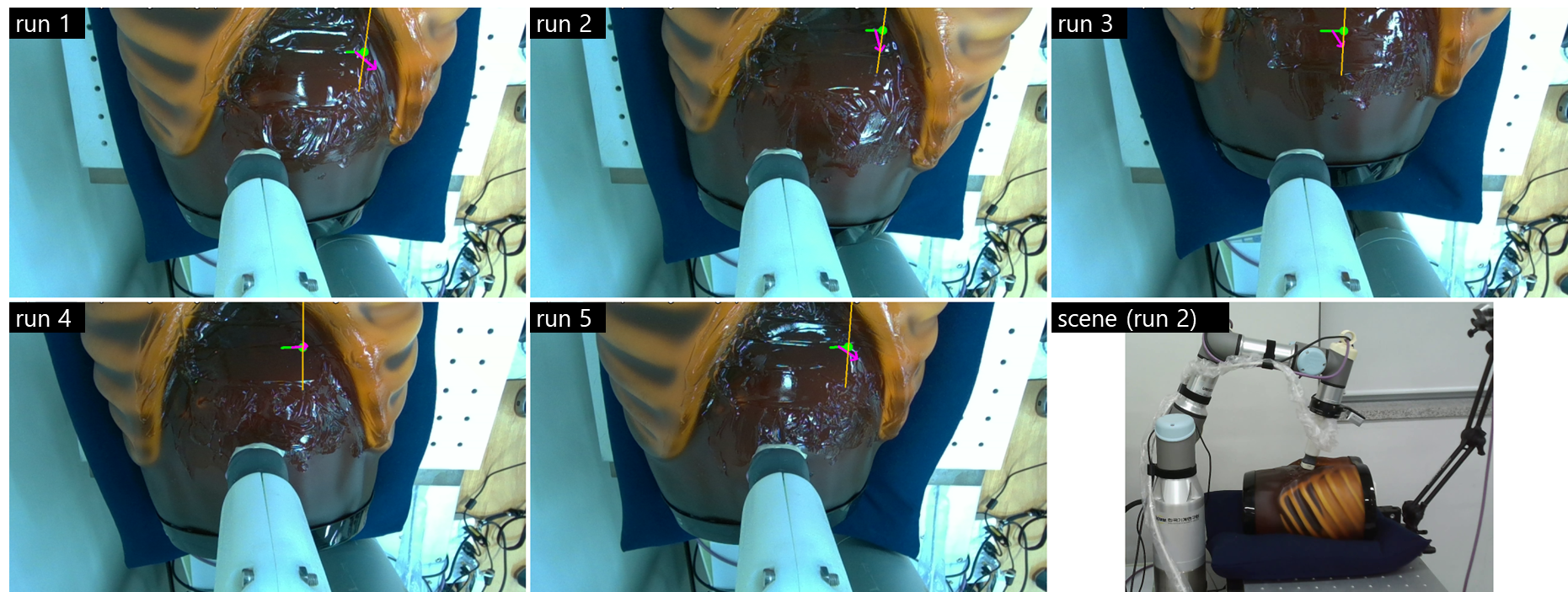}
\caption{Revisit plans of the individual runs in Scenario~3 (probe-camera images, supine position). The green line is the slide-in path (the dot is the start point) and the orange line is the image plane. The last panel shows the experimental scene of run~2.}
\label{fig:s3plans}
\end{figure*}

The revisit images of the five runs and the forces during contact are shown in Fig.~\ref{fig:s3result}. Fig.~\ref{fig:s3result}(a) shows the image held for 10\,s in each run, with the diameter and depth of the lesion marked by the detector overlaid on the image. Fig.~\ref{fig:s3result}(b) shows the pressing force and the resultant force on the three search lines and in the revisit. Against the target of 1.2\,N, the pressing force averaged 1.13--1.28\,N per search line in the search and 1.19--1.20\,N per run (standard deviation 0.12--0.14\,N) during the 10\,s hold. In the revisit, the resultant force stayed at or below 3\,N in all five runs. In the search, it exceeded 3\,N on six search lines in runs~1, 2, and~4, with a maximum of 3.46\,N. All the exceedances occurred at the end of a search line (on the slope rising toward a costal arch or at the moment of stopping). The retreat motion that withdraws the probe above 3\,N was triggered, but no run reached the abort threshold of 5\,N. The slide-in path for the revisit was set in every run on the search line on which the lesion had been observed, as shown in Fig.~\ref{fig:s3plans}.

Success was judged by whether each requirement of the instruction was met, as listed in Table~\ref{tab:s3req}. The requirement on the lesion image was that a round hyperechoic lesion at least 8\,mm in diameter be observed within the liver parenchyma in the hold image. The four requirements of search, revisit, report, and marking were met in all five runs, and the requirement on the lesion image was met in four runs, giving four successes out of five. In the hold images of the four runs (1, 2, 4, and~5), a round hyperechoic nodule 8--9\,mm in diameter at a depth of 4.0--4.2\,cm was observed within the liver parenchyma. In run~3, which was judged a failure, the structure selected by the agent was 7\,mm in diameter at a depth of 5.7\,cm; the agent determined that it was adjacent to a vessel rather than within the liver parenchyma and that a round nodule was not distinct in the hold image.

\begin{table*}[!t]
\caption{Fulfillment of Each Requirement in Scenario 3}
\label{tab:s3req}
\centering
\footnotesize
\begin{tabularx}{\textwidth}{P{0.14\textwidth} L C{0.09\textwidth} C{0.09\textwidth} C{0.09\textwidth} C{0.09\textwidth} C{0.09\textwidth}}
\toprule
Requirement & Criterion & Run 1 & Run 2 & Run 3 & Run 4 & Run 5 \\
\midrule
Transverse search & Scan on search lines in the left--right direction of the patient & 3 lines & 3 lines & 3 lines & 3 lines & 3 lines \\
Revisit of the lesion & 10\,s hold at the position of the selected lesion & Met & Met & Met & Met & Met \\
Image of the lesion & A round hyperechoic lesion (at least 8\,mm in diameter) within the liver parenchyma is observed in the hold image & Met & Met & Not met & Met & Met \\
Report of position and size & Diameter and depth of the lesion are reported & 9\,mm, 4.2\,cm & 9\,mm, 4.0\,cm & 7\,mm, 5.7\,cm & 9\,mm, 4.0\,cm & 8\,mm, 4.0\,cm \\
Marking on the screen & The selected lesion is marked on the hold image & Met & Met & Met & Met & Met \\
\midrule
Outcome & All requirements met & Success & Success & Failure & Success & Success \\
\bottomrule
\end{tabularx}
\end{table*}

\subsection{Summary of Experimental Results}
\label{sec:summary}

In the three scenarios, the agent determined the robot motion by interpreting the ultrasound images in a way suited to the purpose of each scenario. In Scenario~1, the interpretation served mainly to confirm acoustic coupling; in Scenario~2, the change of the cross section observed in the images determined the rotation of the probe; and in Scenario~3, the lesions identified in the images of the search scan determined the position and pose of the revisit. In all 15 runs, the agent completed contact, the scan or the holding of the views, and the return to the home position, and no abort at 5\,N, limit stop, or protective stop occurred.

\subsubsection{Success Rate}
Table~\ref{tab:sr} lists the success rate (SR) and the score of the three scenarios. The success rate is the fraction of runs that met all the success criteria of Table~\ref{tab:scenarios}. The score is the number of requirements met in a run divided by the total number of requirements, averaged over the five runs, with equal weight given to every requirement. The success rate was 12 of 15 runs (80.0\%) and the score was 0.90. The three runs that fell short of the criteria failed only the requirement concerning the image.

\begin{table}[!t]
\caption{Success Rate and Score by Scenario}
\label{tab:sr}
\centering
\footnotesize
\setlength{\tabcolsep}{4pt}
\begin{tabular}{@{}l c c@{}}
\toprule
Scenario & Success rate (SR) & Score \\
\midrule
1. Epigastric scan & 4/5 (80\%) & 0.95 \\
2. Short- and long-axis views of the kidney & 4/5 (80\%) & 0.80 \\
3. Search and revisit of liver lesions & 4/5 (80\%) & 0.96 \\
\midrule
Overall & 12/15 (80.0\%) & 0.90 \\
\bottomrule
\end{tabular}
\end{table}

\begin{figure*}[!t]
\centering
\includegraphics[width=0.8\textwidth]{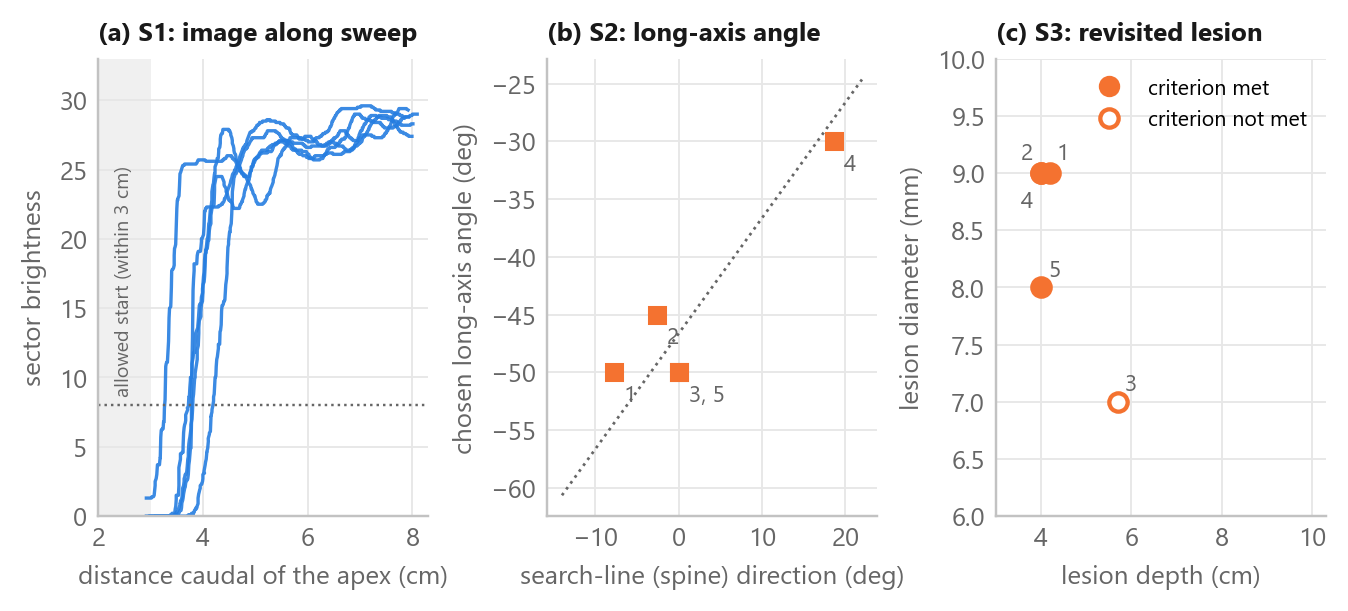}
\caption{Results by task. (a) Sector brightness along the scan path in Scenario~1 (moving median). The horizontal axis is the caudal distance from the apex of the costal arches, the gray region is the range of start points allowed by the success criterion (within 3\,cm), and the dotted line is the threshold for the presence of an image (8). (b) Long-axis angle versus the direction of the search line in Scenario~2. The dotted line has unit slope, and the numbers are run numbers. (c) Depth and diameter of the revisited lesion in Scenario~3. The open circle is the run that did not meet the image criterion.}
\label{fig:task}
\end{figure*}

\subsubsection{Changes in Phantom Placement}
Because the user repositioned the phantom before each of the five runs of every scenario, the scan positions determined by the agent from the camera images differed from run to run according to the placement, as shown in Fig.~\ref{fig:placement}. In Scenario~1, the apex of the costal arches identified by the agent varied over 4.0\,cm in the $X$ direction of the robot and the scan direction over a range of 24\degree. In Scenario~2, the search line varied over 10.5\,cm in the $X$ direction and its direction over a range of 26\degree, and in Scenario~3 the position of the revisited lesion varied over 5.1\,cm in the $X$ direction and 1.6\,cm in the $Y$ direction.

Despite the different placements of the phantom, the results of each task were consistent across the runs. In Scenario~1, the mean pixel brightness of the ultrasound image region exceeded the threshold at 3.3--4.2\,cm caudal to the apex in all five runs and was then maintained to the end of the path, as shown in Fig.~\ref{fig:task}(a). In Scenario~2, when the phantom is rotated the long axis of the kidney rotates by the same angle, so if the long axis is chosen correctly the selected angle and the direction of the search line lie on a straight line of unit slope. The selected long-axis angles were within 5\degree{} of this line, as shown in Fig.~\ref{fig:task}(b). In Scenario~3, the lesions of the four runs that met the image criterion clustered at a depth of 4.0--4.2\,cm and a diameter of 8--9\,mm, as shown in Fig.~\ref{fig:task}(c), and only the structure of run~3, which did not meet the criterion, was deeper and smaller.

\begin{figure*}[!t]
\centering
\includegraphics[width=0.78\textwidth]{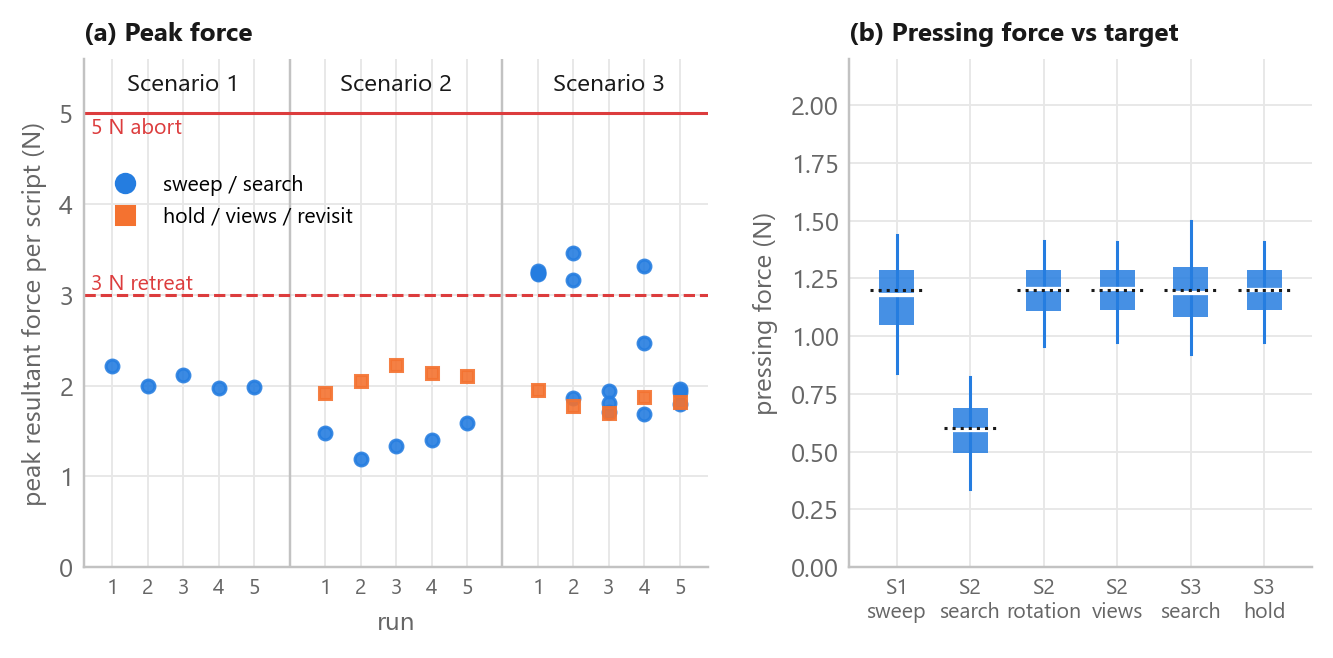}
\caption{Contact forces in the repeated experiments. (a) Peak resultant force of each script run. Circles are scans and searches, and squares are view holds and revisits. The dashed line is the retreat threshold (3\,N) and the solid line is the abort threshold (5\,N). (b) Distribution of the pressing force by phase. Boxes are interquartile ranges, white lines are medians, vertical lines are the 5th--95th percentile ranges, and dotted lines are the targets.}
\label{fig:force}
\end{figure*}

\subsubsection{Contact Force}
As shown in Fig.~\ref{fig:force}(a), no run among the 15 reached 5\,N, and exceedances of 3\,N occurred only in the search of Scenario~3. As shown in Fig.~\ref{fig:force}(b), the median pressing force was 1.18--1.20\,N in the phases with a target of 1.2\,N and 0.59\,N in the search of Scenario~2, in which the target was lowered to 0.6\,N to reduce the amount of gel wiped away; the width of the 5th--95th percentile range was 0.43--0.60\,N.

\begin{figure*}[!t]
\centering
\includegraphics[width=0.82\textwidth]{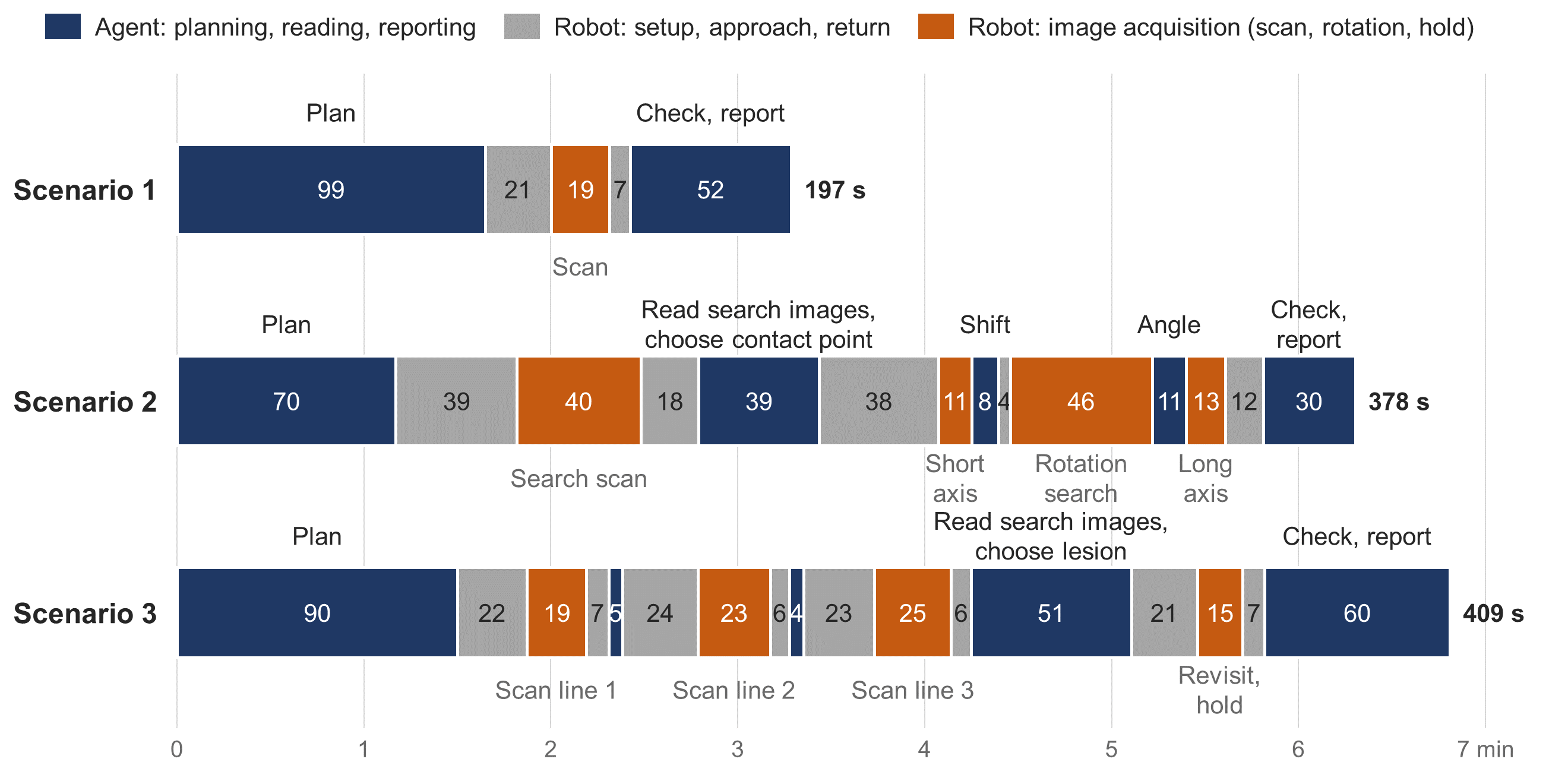}
\caption{Breakdown of the time by scenario (mean of five runs, in seconds), from the user's request to the agent's final report, in procedural order. The labels above the bars are the work done by the agent, and the labels below are the image-acquisition phases of the robot. The agent time includes the time spent waiting for approval of command execution.}
\label{fig:time}
\end{figure*}

\begin{figure}[!t]
\centering
\includegraphics[width=\columnwidth]{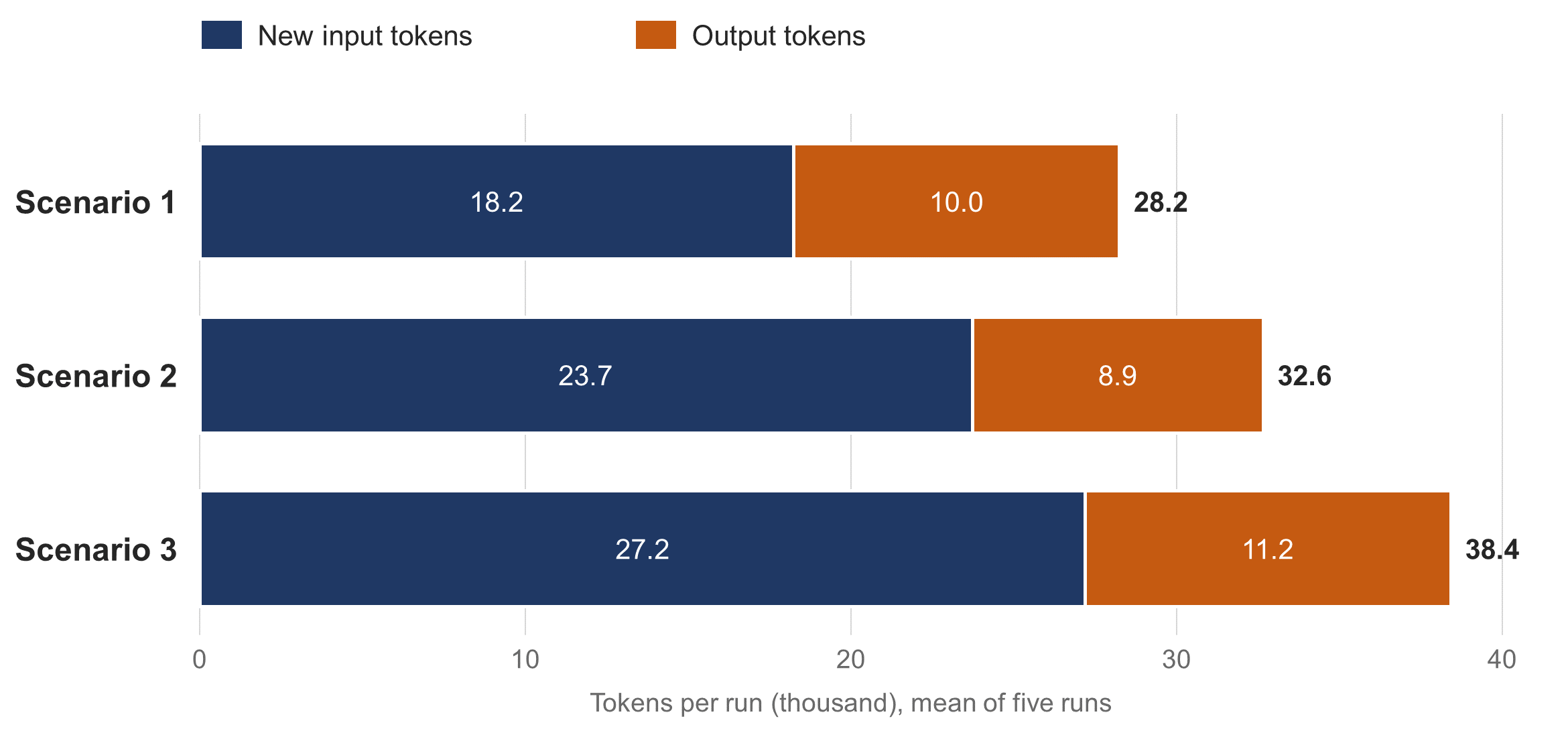}
\caption{Token usage per run by scenario (mean of five runs, in thousands): uncached input tokens and output tokens from the user's request to the final report. Cached input is not included.}
\label{fig:tokens}
\end{figure}

\subsubsection{Time and Cost}
The time and cost of the preparation and of the runs are summarized for each scenario in Table~\ref{tab:time}. The preparation time was spent on understanding the devices, writing the scripts, and revising the contact position and the procedure; the time spent on the refinements in the preliminary runs is not included.

\begin{table}[!t]
\caption{Time and Cost of the Preparation and of the Runs by Scenario (S1--S3; Runs: Mean of Five)}
\label{tab:time}
\centering
\footnotesize
\setlength{\tabcolsep}{4pt}
\begin{tabular}{@{}l c c c@{}}
\toprule
 & S1 & S2 & S3 \\
\midrule
\multicolumn{4}{@{}l}{\textit{Preparation}} \\
\quad Time (min) & 19.3 & 35 & $\approx$19 \\
\quad API calls & 60 & 74 & 80 \\
\quad Output tokens (thousand) & 53 & 103 & 51 \\
\midrule
\multicolumn{4}{@{}l}{\textit{Runs}} \\
\quad Time (min) & 2.4 (2.0--3.1) & 5.8 (5.4--6.1) & 5.8 (5.5--6.1) \\
\quad Robot motion time (s) & 47 & 240 & 199 \\
\quad API calls & 11 & 15 & 16 \\
\quad Output tokens (thousand) & 10.0 & 8.9 & 11.2 \\
\bottomrule
\end{tabular}
\end{table}

Fig.~\ref{fig:time} breaks down the time from the user's request to the agent's final report step by step (mean of five runs). The total time, including the agent's final report, was 3.3\,min for Scenario~1, 6.3\,min for Scenario~2, and 6.8\,min for Scenario~3. The time during which the robot actually acquired images (scanning, rotation, and holding of views) was short: 19\,s, 109\,s, and 82\,s, or 10\%, 29\%, and 20\% of the total, respectively. This was so even though the robot speeds were set low for safety (20--30\,mm/s for motion in free space, 6\,mm/s for the approach to contact, 3\,mm/s for scanning, and 6\degree/s for in-contact rotation). Most of the time was spent elsewhere. The planning, image interpretation, and reporting by the agent accounted for 76\%, 42\%, and 51\% of the total, and the remainder was the setup, approach, and return to the home position that are repeated every time a script is run. This indicates that the bottleneck lies in the reasoning of the agent and the overhead of each script run rather than in the scanning itself.

As shown in Fig.~\ref{fig:tokens}, the mean token usage per run was 28 k for Scenario~1, 33 K for Scenario~2, and 38 K for Scenario~3. Uncached input was 18--27 K tokens and output was 9--11 K tokens. Cached input, which is the re-reading of the preceding conversation, is determined not by the task but by the length of the conversation up to that point and was therefore excluded.

\section{Discussion}
\label{sec:discussion}

The results of this study have the following three implications. First, a robotic ultrasound system can be built without task-specific development. In conventional robotic ultrasound, researchers had to implement, for each task, an algorithm that detects the target structure in the ultrasound image and a visual-servoing controller that uses it. In recent studies based on imitation learning, a large amount of expert demonstration data has to be collected for each disease and a policy trained on it. Neither was needed in this study: the three scenarios were carried out without any additional training of the model. A new organ or examination purpose required only a device description, safety rules, and a natural-language instruction. The agent itself devised an architecture that separates slow reasoning, such as image interpretation, from the fast control loop that maintains the contact force. It then decided the next motion of the robot from its interpretation of the ultrasound images and thereby acquired the images requested by the user. This approach may also be applicable to other examinations that require both medical knowledge and physical contact.

Second, the agent explains why it moves the robot as it does, and the explanation remains on record. The agent derives each probe motion from anatomical knowledge and image interpretation and states the reason in natural language, as in Tables~\ref{tab:s1steps}, \ref{tab:s2steps}, and~\ref{tab:s3steps}. A person can therefore review the reasons for the motions, judge whether they are appropriate, and correct them if they are not. Indeed, user feedback changed the procedure in these experiments. The method of finding the long axis of the kidney by rotating the probe while in contact, and the method of making contact short of the lesion and sliding to it to avoid running short of gel when the lesion is revisited, were implemented by the agent in response to feedback given by the user in natural language (Sections~\ref{sec:s2} and~\ref{sec:s3}). This suggests that an ultrasound specialist could teach the system merely by reviewing the reasons presented by the agent and pointing out problems verbally, without programming or collecting demonstration data. To incorporate the same feedback into a policy learned from demonstrations, additional data would have to be collected and the model retrained.

Third, the system can be improved through use. The skill plugin is the means by which the feedback and experience gained in one task are passed on to the next. Accumulating experience in documents and code rather than in weights has also been proposed in earlier studies \cite{li2026embodiedevo,jia2026agp}; the present study carried it out, with human approval, in experiments on a real medical imaging robot. When a scenario ends, the agent organizes the procedures that worked and the cases of failure into documents and code and updates the plugin after approval by the user. The accumulated code was in fact used in subsequent tasks. Scenario~3 reused the modules for normal alignment, surface height, and force control with the safety layers that had been written in Scenario~2, and the repeated runs of Scenario~2 used the scan script written in Scenario~3 (Table~\ref{tab:code}). The accumulated content can be read and edited by humans, and what was changed and why could be traced from the differences between versions. It is therefore expected that even a specialist who cannot program will be able to improve the system by updating the plugin over repeated examinations with the agent.

This study has the following limitations. First, the experiments were performed on a single abdominal phantom. The phantom does not move, the shape of its surface and the positions of its internal structures are fixed, and the image quality does not vary greatly from run to run. The conditions are different in the human body. Organs move with respiration, body habitus and organ positions differ between individuals, tissue deforms under the pressure of the probe, and bowel gas and rib shadows obscure the image. Respiratory motion in particular bears directly on Scenarios~2 and~3: the kidney and the liver move in the craniocaudal direction with each breath, whereas both scenarios assume that a structure stays where it was found, so they cannot be applied to a patient as they are. Clinical application should therefore begin with targets that are little affected by these factors, such as the carotid artery, breast, prostate, or the thyroid, which move little with respiration.

Second, the image interpretation by the agent is not performed in real time. Because a single interpretation takes several seconds or more, interpretation was performed only after a scan had ended or while the probe was held in contact, and it could not be used for continuous image-guided adjustment of the probe. A target that moves with respiration therefore cannot be followed. Without real-time interpretation, this can be mitigated by acquiring and revisiting during a breath-hold or by synchronizing the probe motion with the respiratory phase. A more fundamental solution is faster interpretation. If the interpretation time is reduced with a faster model or with a dedicated server, the images can be interpreted at regular intervals during a scan to correct the path. Alternatively, the agent can call, as a tool, a learning-based image-interpretation model that runs in real time, which would allow a moving target to be tracked and the probe to be adjusted continuously.

Third, the safety checks are not independent of the agent. The retreat and the abort at the force limits and the path check before execution are all code written by the agent (Section~\ref{sec:scripts}), so an omission in that code is also an omission in the checks. This problem can be solved by placing the safety checks outside the agent: the scripts written by the agent would not send commands to the robot directly but would pass through a fixed, human-verified layer. For the contact force, this can be complemented by enforcing the force limit at the level of the robot controller and by feeding the surface shape obtained with the depth camera forward into the velocity in the contact direction.

Fourth, the conditions required for clinical application were not addressed. In the present system, the ultrasound images and the camera images are transmitted to an external model server, so application to patients would require an on-premises model or de-identification of the images. In addition, the code written by the agent may differ from run to run, which makes it difficult to apply existing medical-device verification procedures, which assume fixed software. One option is to limit the scope of verification to a fixed, human-verified layer and to the approved skill plugin (Section~\ref{sec:plugin}).

\section{Conclusion}
\label{sec:conclusion}

This paper proposed agentic robotic ultrasound, in which a general-purpose LLM coding agent writes the control code itself instead of calling tools prepared in advance. To the best of the authors' knowledge, this is the first robotic ultrasound system driven by such a coding agent. Without demonstration data or task-specific training, and given only a device description, safety rules, and natural-language instructions, the agent wrote the perception, calibration, and force-control code by itself and decided each probe motion from its anatomical knowledge and its interpretation of the ultrasound images. On an upper-abdominal phantom, the agent carried out three tasks, namely a scan from the epigastrium, acquisition of the short- and long-axis views of the kidney, and the search for and revisit of a liver lesion, and met the success criteria in 12 of 15 runs (80\%), with the phantom repositioned before every run and without user guidance. Because the agent states the reason for each motion in natural language, a human can review the scanning strategy and correct it verbally, and the procedures and code that worked are accumulated, after human approval, in a skill plugin that is reused in subsequent tasks. These results show that LLM-based robot control can extend beyond object manipulation to medical robotic tasks that require both anatomical knowledge and contact control, and suggest that a new organ or examination purpose could be addressed with a natural-language instruction rather than with new data or new tools. The present study is limited to a single phantom; future work will address application to human subjects, real-time image interpretation, and a safety layer that is independent of the agent.

\section*{Acknowledgments}
This work was supported by Institutional Research Project by Korea Institute of Machinery and Materials (KIMM), Technology Development Program (RS-2024-00512145) funded by the Ministry of SMEs and Startups (MSS, Korea), and Korea Health Technology R\&D Project through the Korea Health Industry Development Institute (KHIDI), funded by the Ministry of Health \& Welfare, Republic of Korea (grant number : RS-2022-KH129266)


\begin{thebibliography}{36}

\bibitem{jiang2023survey}
Z. Jiang, S. E. Salcudean, and N. Navab, ``Robotic ultrasound imaging: State-of-the-art and future perspectives,'' \emph{Med. Image Anal.}, 2023, arXiv:2307.05545.

\bibitem{virga2016}
S. Virga, O. Zettinig, M. Esposito, \emph{et al.}, ``Automatic force-compliant robotic ultrasound screening of abdominal aortic aneurysms,'' in \emph{Proc. IEEE/RSJ Int. Conf. Intell. Robots Syst. (IROS)}, 2016, pp. 508--513.

\bibitem{hennersperger2017}
C. Hennersperger, B. Fuerst, S. Virga, \emph{et al.}, ``Towards MRI-based autonomous robotic US acquisitions: A first feasibility study,'' \emph{IEEE Trans. Med. Imag.}, vol. 36, no. 2, pp. 538--548, 2017.

\bibitem{gilbertson2015}
M. W. Gilbertson and B. W. Anthony, ``Force and position control system for freehand ultrasound,'' \emph{IEEE Trans. Robot.}, vol. 31, no. 4, pp. 835--849, 2015.

\bibitem{jiang2020normal}
Z. Jiang, M. Grimm, M. Zhou, \emph{et al.}, ``Automatic normal positioning of robotic ultrasound probe based only on confidence map optimization and force measurement,'' \emph{IEEE Robot. Autom. Lett.}, vol. 5, no. 2, pp. 1342--1349, 2020.

\bibitem{li2021drl}
K. Li, J. Wang, Y. Xu, \emph{et al.}, ``Autonomous navigation of an ultrasound probe towards standard scan planes with deep reinforcement learning,'' in \emph{Proc. IEEE Int. Conf. Robot. Autom. (ICRA)}, 2021, pp. 8302--8308.

\bibitem{bi2026anatomy}
Y. Bi, F. Han, Y. Su, \emph{et al.}, ``From freehand demonstrations to autonomous robotic ultrasound: An anatomy-anchored learning framework,'' arXiv:2610.32525, 2026.

\bibitem{li2025liver}
Z. Li, Y. Xu, L. Zhang, \emph{et al.}, ``Beyond hospital reach: Autonomous lightweight ultrasound robot for liver sonography,'' arXiv:2510.08106, 2025.

\bibitem{ma2026kidney}
X. Ma and H. Zhang, ``Towards autonomous robotic kidney ultrasound: Spatial-efficient volumetric imaging via template guided optimal pivoting,'' arXiv:2602.16641, 2026.

\bibitem{zhang2026usvla}
C. Zhang, X. Wu, G. Yan, \emph{et al.}, ``US-VLA: An ultrasound vision-language-action model for embodied abdominal scanning,'' arXiv:2608.16074, 2026.

\bibitem{ahn2022saycan}
M. Ahn, A. Brohan, N. Brown, \emph{et al.}, ``Do as I can, not as I say: Grounding language in robotic affordances,'' arXiv:2204.01691, 2022.

\bibitem{liang2022cap}
J. Liang, W. Huang, F. Xia, \emph{et al.}, ``Code as policies: Language model programs for embodied control,'' arXiv:2209.07753, 2022.

\bibitem{kumar2026aor}
V. Kumar, ``Act-Observe-Rewrite: Multimodal coding agents as in-context policy learners for robot manipulation,'' arXiv:2603.04466, 2026.

\bibitem{fu2026capx}
L. Fu, J. Yu, K. El-Refai, \emph{et al.}, ``CaP-X: A framework for benchmarking and improving coding agents for robot manipulation,'' arXiv:2603.22435, 2026.

\bibitem{tsui2026faea}
B. Y. Tsui, A. Y. Fang, and T. J. Hwu, ``Demonstration-free robotic control via LLM agents,'' in \emph{Proc. IEEE/RSJ Int. Conf. Intell. Robots Syst. (IROS)}, 2026, arXiv:2601.20334.

\bibitem{chu2026openrua}
Z. Chu, E. T. Barr, C. Le Goues, \emph{et al.}, ``OpenRUA: Robot-use agents are zero-shot visuomotor policies,'' arXiv:2610.02459, 2026.

\bibitem{talwar2026local}
R. Talwar, E. Nijs, A. Verleysen, \emph{et al.}, ``Generalizing manipulation skills with a local coding agent,'' arXiv:2609.26499, 2026.

\bibitem{gao2026hexashell}
H. Gao, J. Zeng, A. Zhou, \emph{et al.}, ``HexaShell: A universal harness for robot coding agents in simulation and the real world,'' arXiv:2610.23479, 2026.

\bibitem{ge2026urai}
S. Ge, A. Zhou, J. Zeng, \emph{et al.}, ``Make code as policy great again: Frontier agents write, call, and evolve robot tools,'' arXiv:2609.39018, 2026.

\bibitem{xu2026safeharness}
B. Xu, Y. Shang, Z. Dong, \emph{et al.}, ``Coding agents with harness for safe robot control,'' arXiv:2609.20822, 2026.

\bibitem{xiao2026enpire}
W. Xiao, J. Xie, T. Zhang, \emph{et al.}, ``ENPIRE: Agentic robot policy self-improvement in the real world,'' in \emph{Proc. Conf. Robot Learn. (CoRL)}, 2026, arXiv:2606.19980.

\bibitem{grid2026agentic}
Grid Robotics (Q. Lan, D. Li, S. Li, \emph{et al.}), ``Envisioning agentic robotics: A new era of robotic systems,'' arXiv:2611.18359, 2026.

\bibitem{jin2026agro}
S. Jin, Z. Chen, P. Satish, \emph{et al.}, ``AGRO-SUVIDE: Agentic robotics for surgical viscoelastic debridement,'' arXiv:2609.34823, 2026.

\bibitem{ng2026endorsi}
C. K. Ng, Y. Zhang, T. Wu, \emph{et al.}, ``EndoRSI: Physical-evidence-driven recursive improvement of endoscopic robot policies,'' arXiv:2610.13376, 2026.

\bibitem{xu2024miccai}
H. Xu, J. Wu, G. Cao, \emph{et al.}, ``Transforming surgical interventions with embodied intelligence for ultrasound robotics,'' in \emph{Proc. Med. Image Comput. Comput.-Assist. Intervent. (MICCAI)}, 2024, arXiv:2406.12651.

\bibitem{xu2024arxiv}
H. Xu, J. Wu, G. Cao, \emph{et al.}, ``Enhancing surgical robots with embodied intelligence for autonomous ultrasound scanning,'' arXiv:2405.00461, 2024.

\bibitem{chen2025uspilot}
M. Chen, S. Fan, G. Cao, \emph{et al.}, ``USPilot: An embodied robotic assistant ultrasound system with large language model enhanced graph planner,'' arXiv:2502.12498, 2025.

\bibitem{bi2026agent}
Y. Bi, Y. Zhou, P. Liu, \emph{et al.}, ``From scanning guidelines to action: A robotic ultrasound agent with LLM-based reasoning,'' arXiv:2603.14393, 2026.

\bibitem{huang2026ragruss}
D. Huang, Z. Cong, N. Navab, \emph{et al.}, ``RAG-RUSS: A retrieval-augmented robotic ultrasound for autonomous carotid examination,'' in \emph{Proc. IEEE Int. Conf. Robot. Autom. (ICRA)}, 2026, pp. 10275--10282, arXiv:2603.01153.

\bibitem{zhang2026fs}
F. Zhang, X. Wang, X. Yang, \emph{et al.}, ``EmbodiedUS-FS: Fast slow intelligence for ultrasound robotics,'' arXiv:2606.22319, 2026.

\bibitem{song2025ivs}
T. Song, F. Li, Y. Bi, \emph{et al.}, ``Intelligent virtual sonographer (IVS): Enhancing physician-robot-patient communication,'' in \emph{Proc. Med. Image Comput. Comput.-Assist. Intervent. (MICCAI)}, 2025, arXiv:2507.13052.

\bibitem{wu2026forceu}
X. Wu, C. Zhang, G. Yan, \emph{et al.}, ``ForceU-VLA: A force-aware vision-language-action model for embodied ultrasound scanning,'' arXiv:2608.15009, 2026.

\bibitem{tan2026forca}
X. Tan, Y. Wang, Z. Wang, and W. Yuan, ``FORCA: A force-aware coding agent for contact-rich robot manipulation,'' arXiv:2610.31841, 2026.

\bibitem{seo2026usrobotscan}
J. Seo, ``us-robot-scan: A skill plugin for agentic robotic ultrasound,'' GitHub repository, 2026. [Online]. Available: \url{https://github.com/JSeo-KIMM/roboticUS/tree/main/plugins/us-robot-scan}

\bibitem{li2026embodiedevo}
W. Li, Y. Chi, Y. Zheng, \emph{et al.}, ``EmbodiedEvo: Self-evolving coding agent for physical intelligence,'' arXiv:2610.18867, 2026.

\bibitem{jia2026agp}
M. Jia, Y. Lin, X. Zhang, \emph{et al.}, ``Agent as policy for robotic manipulation,'' arXiv:2609.12541, 2026.

\end{thebibliography}
\end{document}